\documentclass[10pt]{article}
\usepackage[preprint]{tmlr}

\usepackage{amsmath,amssymb,amsfonts}
\usepackage{booktabs}
\usepackage{graphicx}
\usepackage{multirow}
\usepackage{algorithm}
\usepackage{url}
\usepackage{hyperref}
\graphicspath{{figures/}}

\title{Asymmetric 3D Weight Autoencoders with Emergent Micro-Incoherence and Transcendental-Free Companding for LLM Compression}

\author{\name Harsh Kumar}

\begin{document}
\maketitle

\begin{abstract}
Compressing Large Language Model (LLM) weights with a single shared neural autoencoder offers a lightweight, calibration-free alternative to activation-dependent post-training quantization (PTQ) and per-layer vector codebooks. In practice, conventional weight autoencoders face two barriers: dimensionality-reducing bottlenecks saturate near an information-theoretic $\approx 3.01\text{ dB}$ Signal-to-Noise Ratio (SNR) ceiling on high-entropy weight matrices, while dense MLP or convolutional decoders require $45$--$500$ multiply-accumulate operations (MACs) per weight---far exceeding the dequantization cost of scalar group quantization or OCP microscaling formats (\texttt{MXFP4}/\texttt{MXFP6}). We introduce two calibration-free, rotation-free 3D weight autoencoder codecs: \textbf{cross-layer fusion} (\texttt{3D-AE}), which stacks consecutive layers of the same projection family into 3D weight cubes, and \textbf{intra-layer self-folding} (\texttt{3D-Fold}), which folds each weight matrix onto itself along rows or columns using a $1$-bit-per-layer orientation flag. Both pair a $1{,}280$-parameter offline MLP encoder with an online decoder comprising an odd quadratic de-compander and a $4{\times}4$ linear projection---requiring only \textbf{5.0 MACs/weight}, $24$ decoder weights per branch, byte-aligned nibbles, and zero transcendental or lookup-table (LUT) operations at $4.25\text{ BPW}$ ($g{=}64$). Mechanistic inspection across seven LLMs reveals that from unconstrained random initialization, weight-only training spontaneously discovers both a near-orthogonal $\pm 0.5$ Walsh--Hadamard $4{\times}4$ micro-rotation ($\|W_{\mathrm{dec}}-\mathrm{diag}\|_F/\|W_{\mathrm{dec}}\|_F \in [0.846,0.878] \approx \sqrt{3/4}=0.866$, condition number $\kappa \in [1.02,1.27]$) and strictly positive super-linear de-companding ($c_k > 0$ on $100\%$ of channels), mimicking non-uniform Gaussian quantization without a LUT. Across seven open-weight LLMs spanning $0.5\text{B}$ to $7.24\text{B}$ parameters (\texttt{Qwen2.5-0.5B/1.5B/3B}, \texttt{TinyLlama-1.1B}, \texttt{SmolLM2-1.7B}, \texttt{Phi-3.5-mini-instruct}, and \texttt{Mistral-7B-v0.1}), our $4.25\text{ BPW}$ codecs raise weight SNR by $+1.09$--$1.76\text{ dB}$ over \texttt{MXFP4} ($19.66$--$20.47\text{ dB}$ vs.\ $18.57$--$18.76\text{ dB}$) and $+0.50$--$1.36\text{ dB}$ over \texttt{GroupRTN}/\texttt{Hadamard}, achieve best \texttt{C4} perplexity ($8.844$) and Top-1 agreement ($89.94\%$) on \texttt{Mistral-7B-v0.1}, transfer zero-shot from $0.5\text{B}$ to $1.5\text{B}$--$7.2\text{B}$ models with zero gradient updates, and retain $97.62\%$ of \texttt{FP16} accuracy across six zero-shot reasoning benchmarks ($63.24\%$ vs.\ $64.79\%$ \texttt{FP16} and $63.26\%$ \texttt{MXFP4}), with tight three-seed stability ($\pm 0.02\text{ dB}$ SNR, $\pm 0.14$ PPL). Finally, layer-wise kurtosis, cross-layer RMS jumps, and channel-variance anisotropy analyses explain precisely when \texttt{3D-AE} outperforms \texttt{3D-Fold}, why \texttt{Phi-3.5-mini} and \texttt{Qwen2.5-3B} exhibit distinct routing flips, and where uniform sub-$3$-bit coding fails. Prototype ARM NEON and Apple Metal kernels achieve $6.18\times$--$8.03\times$ and $10.99\times$--$13.75\times$ decode speedups over eager PyTorch within $\le 9.31{\times}10^{-10}$ max error. Code and reproduction scripts are publicly available at \url{https://github.com/harshvardhankumarh/llm-3d-compress}.
\end{abstract}

\section{Introduction}
Large Language Models (LLMs) store hundreds of millions to tens of billions of parameters in 16-bit floating-point (\texttt{FP16}/\texttt{BF16}) format, imposing severe memory-capacity and bandwidth bottlenecks during deployment. Autoregressive inference splits into two regimes: prompt \emph{prefill}, which processes tokens in parallel and is typically compute-bound, and token-by-token \emph{decoding}, which executes small-batch ($B \approx 1$) matrix--vector products. Because each decode step streams nearly every model weight from memory to emit one token, generation throughput is fundamentally \textbf{memory-bandwidth bound}. Compressing weights from 16 bits toward 4 bits reduces memory traffic by up to $4\times$, enabling lower-latency local serving and larger models on memory-constrained hardware.

Existing weight-compression methods occupy three main points in the accuracy--simplicity design space:
\begin{itemize}
    \item \textbf{Data-free scalar and microscaling formats:} Group-wise round-to-nearest (\texttt{GroupRTN}), \texttt{ZeroQuant}~\citep{yao2022zeroquant}, and OCP microscaling formats (\texttt{MXFP4/6/8})~\citep{ocp2023mx} compress weights rapidly without calibration text, while \texttt{LLM.int8()}~\citep{dettmers2022llmint8} isolates emergent outliers in higher precision. However, uniform 4-bit grids struggle with heavy-tailed outliers, mixed-precision paths complicate pure low-bit kernels, and unaligned 6-bit \texttt{MXFP6} incurs costly cross-byte bit-shifting in software.
    \item \textbf{Calibration-dependent PTQ:} \texttt{GPTQ}~\citep{frantar2023gptq}, \texttt{AWQ}~\citep{lin2024awq}, \texttt{SpQR}~\citep{dettmers2024spqr}, and \texttt{SqueezeLLM}~\citep{kim2024squeezellm} achieve strong 3--4-bit perplexity via activation statistics, inverse Hessians, or sparse outlier matrices paired with non-uniform lookup tables (LUTs). In return, fidelity can vary under calibration domain shift and irregular representations complicate branch-free SIMD execution.
    \item \textbf{Incoherence rotations and vector codebooks:} \texttt{QuIP\#}~\citep{tseng2024quipsharp}, \texttt{QuaRot}~\citep{ashkboos2024quarot}, \texttt{AQLM}~\citep{egiazarian2024aqlm}, and \texttt{QTIP}~\citep{tseng2024qtip} reach state-of-the-art sub-4-bit accuracy through Walsh--Hadamard rotations, multi-codebook sums, or trellis coding, but require online orthogonal transforms, trellis state tracking, or per-layer LUT gathers.
\end{itemize}

Training a single shared neural autoencoder directly on weight tensors offers a clean, data-free alternative that avoids calibration corpora, full-matrix online Hadamard rotations, and per-layer LUTs. Yet naive weight autoencoders suffer from two barriers: dimensionality-reducing bottlenecks hit an unavoidable distortion floor ($\approx 3.01\text{ dB}$ SNR on high-entropy weights), and dense MLP or convolutional decoders require tens to hundreds of MACs per weight.

\paragraph{Contributions.} To make neural weight autoencoders competitive in fidelity, interpretability, transferability, and decode simplicity without calibration data, online rotations, or LUTs, we make five contributions:
\begin{enumerate}
    \item \textbf{Cross-Layer and Intra-Layer 3D Weight Formulations (\texttt{3D-AE} \& \texttt{3D-Fold}):} We exploit recurring spatial textures across consecutive layers of the same projection family (\texttt{3D-AE}) and introduce intra-layer self-folding (\texttt{3D-Fold}) with a $1$-bit-per-layer row/column selector so heterogeneous or fused-projection matrices (e.g., \texttt{Phi-3.5-mini}) remain decoupled (Section~\ref{sec:method}).
    \item \textbf{Asymmetric 5.0-MAC Transcendental-Free Codec \& Byte-Aligned Layout:} We pair a $1{,}280$-parameter offline MLP encoder with an online decoder using only an odd quadratic de-compander and a $4{\times}4$ projection ($5.0\text{ MACs/weight}$, $24$ params/branch, byte-aligned nibbles, zero LUTs), provide complete training hyperparameters, bit-packing memory layouts, and Structure-of-Arrays (SoA) SIMD pseudocode, and validate via ARM NEON ($6.18\times$--$8.03\times$) and Apple Metal ($10.99\times$--$13.75\times$) kernels (Section~\ref{sec:systems}).
    \item \textbf{Seven-Model ($0.5\text{B}$--$7.24\text{B}$), Zero-Shot Reasoning, Transfer, and Multi-Seed Evaluation:} We benchmark seven LLMs (including \texttt{Mistral-7B-v0.1}) against \texttt{FP16}, \texttt{MXFP8/6/4}, \texttt{GroupRTN-INT4}, \texttt{Hadamard-INT4}, PTQ baselines, and \texttt{ResidualVQ}; quantify perplexity-to-zero-shot impact across six reasoning tasks with standard errors and $p$-values; evaluate zero-shot cross-model codec transfer ($0.5\text{B} \to 1.1\text{B}$--$7.2\text{B}$); and verify three-seed training stability (Section~\ref{sec:experiments}).
    \item \textbf{Discovery of Emergent Micro-Incoherence and Super-Linear Companding:} We show empirically across all seven models that unconstrained weight-only training spontaneously converges to a near-orthogonal $\pm 0.5$ $4{\times}4$ Walsh--Hadamard rotation paired with strictly positive quadratic tail expansion---providing a mechanistic explanation for the codec's $+1.1$--$1.8\text{ dB}$ SNR gains (Section~\ref{sec:mechanism}).
    \item \textbf{Quantitative Structural Regime and Failure Analysis:} Using layer-wise kurtosis, cross-layer RMS ratios, and row/column channel-variance anisotropy across all seven models, we establish concrete criteria predicting when \texttt{3D-AE} beats \texttt{3D-Fold}, when \texttt{3D-Fold} recovers \texttt{3D-AE} failures, why \texttt{Phi-3.5-mini} ($89/39 \to 67/61$) and \texttt{Qwen2.5-3B} ($32/220 \to 218/34$) exhibit distinct routing flips, and where uniform sub-$3$-bit quantization fails (Section~\ref{sec:structure}).
\end{enumerate}

\section{Related Work}
\paragraph{Scalar and Outlier-Aware Quantization.} \texttt{LLM.int8()}~\citep{dettmers2022llmint8} identified emergent activation outliers above $6.7\text{B}$ parameters and isolated outlier columns in \texttt{FP16} alongside \texttt{INT8} matrix multiplication. \texttt{ZeroQuant}~\citep{yao2022zeroquant} paired fine-grained group weight quantization with token-wise activation quantization and layer-wise distillation, while \texttt{SmoothQuant}~\citep{xiao2023smoothquant} shifted activation outlier difficulty into weights via offline per-channel scaling for \texttt{W8A8} execution.

\paragraph{Second-Order, Salience-Aware, and Sparse PTQ.} \texttt{GPTQ}~\citep{frantar2023gptq} scaled approximate second-order rounding compensation using Cholesky-decomposed inverse Hessians, whereas \texttt{AWQ}~\citep{lin2024awq} protected the ${<}1\%$ most salient channels using activation-derived scales. For near-lossless $3$--$4$-bit quality, \texttt{SpQR}~\citep{dettmers2024spqr} extracts sensitivity-ranked outliers into sparse \texttt{FP16} storage and \texttt{SqueezeLLM}~\citep{kim2024squeezellm} pairs non-uniform LUT centroids with dense-and-sparse outliers. For fine-tuning, \texttt{QLoRA}~\citep{dettmers2023qlora} introduced $4$-bit NormalFloat (\texttt{NF4}) quantization with double-quantized scales.

\paragraph{Incoherence Processing, Vector Codebooks, and Microscaling.} \texttt{QuIP}~\citep{chee2023quip} suppressed weight outliers using orthogonal Kronecker rotations prior to LDLQ rounding, accelerated in \texttt{QuIP\#}~\citep{tseng2024quipsharp} via $O(n\log n)$ Walsh--Hadamard transforms and $E_8$-lattice codebooks. \texttt{QuaRot}~\citep{ashkboos2024quarot} and \texttt{SpinQuant}~\citep{liu2024spinquant} extended randomized or learned rotations across residual paths for end-to-end $4$-bit inference. For sub-$4$-bit vector coding, \texttt{AQLM}~\citep{egiazarian2024aqlm} sums multi-codebook entries and \texttt{QTIP}~\citep{tseng2024qtip} combines Hadamard incoherence with stateful trellis quantization. Finally, the OCP Microscaling (\texttt{MX}) standard~\citep{ocp2023mx} defines shared-exponent $32$-element blocks (\texttt{MXFP8/6/4}) for data-free compression, though software unpacking requires bit-field extraction and subnormal fixups. In contrast, \texttt{3D-AE} and \texttt{3D-Fold} require zero calibration text, zero online Hadamard activation transforms, and zero per-layer LUTs, decoding byte-aligned integer latents in $5.0\text{ MACs/weight}$.

\section{Asymmetric 3D Weight Autoencoders: \texttt{3D-AE} and \texttt{3D-Fold}}
\label{sec:method}
\begin{figure}[t]
\centering
\includegraphics[width=\linewidth]{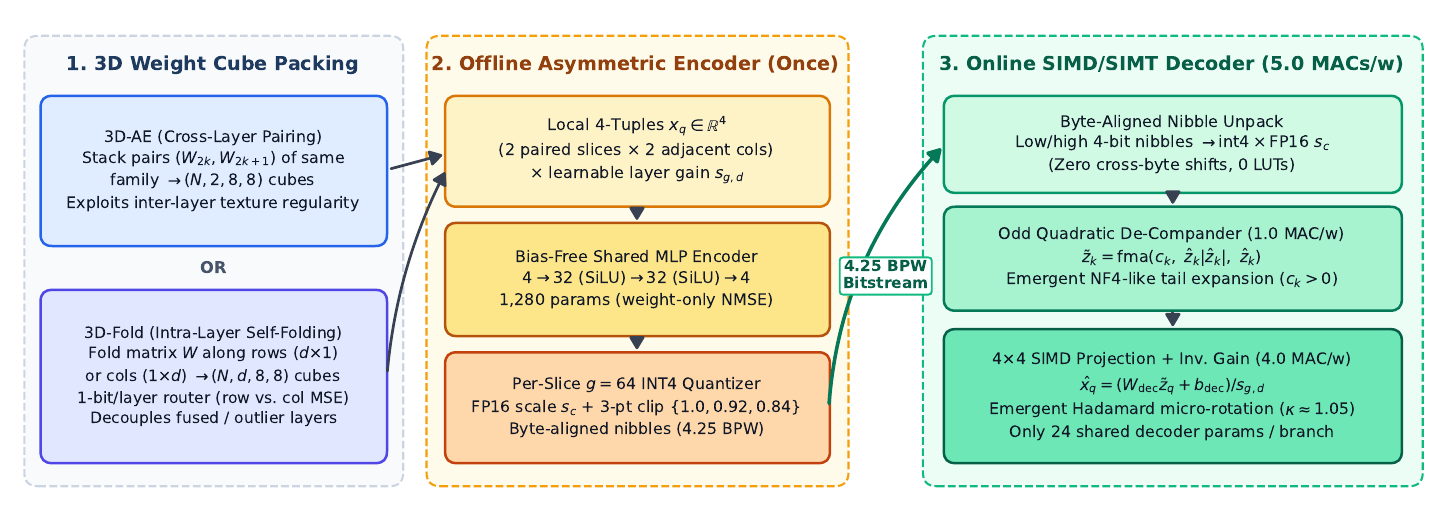}
\caption{Overview of \texttt{3D-AE} and \texttt{3D-Fold}: (1) 3D weight cube packing via consecutive-layer pairing or intra-layer row/column self-folding; (2) offline bias-free MLP encoder ($1{,}280$ params) and per-slice $g{=}64$ byte-aligned \texttt{INT4} quantization; (3) online branch-free $5.0$-MAC SIMD/SIMT decoder using only $24$ shared parameters per branch.}
\label{fig:arch_overview}
\end{figure}

Figure~\ref{fig:arch_overview} illustrates our three-stage framework: (1) organizing weight tensors into 3D cubes either across consecutive layers (\texttt{3D-AE}) or within a single matrix (\texttt{3D-Fold}); (2) an asymmetric offline MLP encoder with two-level scaling and $3$-point scale refinement; and (3) an online branch-free $5.0$-MAC SIMD/SIMT decoder.

\subsection{3D Cross-Layer Pairing (\texttt{3D-AE}) and Intra-Layer Self-Folding (\texttt{3D-Fold})}
Transformer projections often exhibit consistent spatial weight textures across consecutive layers of the same family (Appendix~\ref{app:heatmaps}): \texttt{q\_proj} and \texttt{k\_proj} display recurring horizontal head-group banding, \texttt{v\_proj} displays fine block-column variation, and \texttt{o\_proj} displays vertical striping aligned with residual channels. To exploit this regularity, \textbf{\texttt{3D-AE}} pairs consecutive matrices $(W^{(p)}_{2k}, W^{(p)}_{2k+1})$ within each projection family $p$ and partitions them into $2{\times}8{\times}8$ cubes $X \in \mathbb{R}^{N\times 2\times 8\times 8}$, zero-padding boundaries not divisible by $8$ (or depth for a trailing odd layer).

However, cross-layer pairing degrades when consecutive layers exhibit sharp magnitude jumps or fused sub-projections (e.g., \texttt{Phi-3.5-mini} \texttt{qkv\_proj} and \texttt{gate\_up\_proj}; Section~\ref{sec:structure}). To decouple layers completely, \textbf{\texttt{3D-Fold}} folds each matrix $W \in \mathbb{R}^{H\times W_{\text{in}}}$ strictly onto itself. For an even fold depth $d \in \{2,4,6\}$, \texttt{3D-Fold} partitions $W$ either along rows ($d{\times}1$ grid, slice $\lceil H/d \rceil \times W_{\text{in}}$) or columns ($1{\times}d$ grid, slice $H \times \lceil W_{\text{in}}/d \rceil$), then tiles the stacked depth-$d$ volume into $(N, d, 8, 8)$ cubes processed as $(2\text{ folds}\times 2\text{ cols})$ $4$-tuples at $g{=}64$. We train two lightweight $1{,}304$-parameter branches (\texttt{row\_ae} and \texttt{col\_ae}) inside one checkpoint and store a $1$-bit-per-layer orientation flag (\texttt{0}=row, \texttt{1}=col) chosen by full-layer reconstruction MSE. Only the selected branch executes at inference, preserving exact $5.0\text{ MACs/weight}$ decode cost.

\subsection{Matched 4-Quad Companding Encoder, Two-Level Scaling, and Quantization}
Each cube of shape $(d, 8, 8)$ is reshaped into $16d$ local $4$-tuples $x_q \in \mathbb{R}^4$ coupling two paired depth slices $(d_0, d_1) = (2p, 2p{+}1)$ across two adjacent columns $(2c_p, 2c_p{+}1)$. Rather than compressing dimensionality---which imposes an information-theoretic $\approx 3.01\text{ dB}$ SNR floor on i.i.d.\ Gaussian weights---our codec maps $x_q$ to a dimension-preserving quantized latent $z_q \in \mathbb{R}^4$.

Offline, each slice $d$ in unit $g$ applies a learnable positive gain $s_{g,d} = \exp(\alpha_{g,d})$ (clamped to $[-8, 8]$ in log space) before passing $s_{g,d}\cdot x_q$ through a shared bias-free MLP encoder $E_\theta: \mathbb{R}^4 \to \mathbb{R}^{32} \to \mathbb{R}^{32} \to \mathbb{R}^4$ with \texttt{SiLU} activations ($1{,}280$ parameters). Omitting encoder biases preserves zero-mean weight symmetry and prevents DC offsets from inflating block scales. At deployment, dividing by $s_{g,d}$ (fused into $W_{\text{dec}}$ or applied once per quad) rescales decoded weights without extra decode MACs.

Latents are quantized per contiguous group of $g$ elements ($g{=}64$, matching one $8{\times}8$ slice) using the Straight-Through Estimator (STE)~\citep{bengio2013ste}. With block scale $s_c = \max(\|z_c\|_\infty, 10^{-8})/\mathrm{span}$:
\begin{equation}
q = \mathrm{clip}\!\left(\left\lfloor \frac{z_c}{s_c} + \delta \right\rceil, q_{\min}, q_{\max}\right), \qquad \hat{z}_c = (q - \delta)\cdot s_c,
\label{eq:quant}
\end{equation}
using signed levels $[-2^{b-1}, 2^{b-1}{-}1]$ ($\delta{=}0$, $\mathrm{span}{=}2^{b-1}{-}1$) for $b \in \{4,8\}$ and symmetric mid-riser levels $[0, 2^b{-}1]$ ($\delta{=}(2^b{-}1)/2$, $\mathrm{span}{=}\delta$) for packed $b \in \{2,3\}$. During offline compression, each block's scale $s_c$ is refined over a $3$-point clipping grid $\{1.0, 0.92, 0.84\}$ by minimum block MSE and stored in \texttt{FP16}.

\paragraph{Why both global $s_{g,d}$ and local $g{=}64$ scales are needed.} Global $s_{g,d}$ aligns overall matrix magnitudes across layers (${\sim}1\text{M}$--$50\text{M}$ weights) so all units share a common encoder operating range, while local $s_c$ at $g{=}64$ assigns an independent \texttt{FP16} scale to every $8{\times}8$ slice, isolating spatial outliers between paired slices for only $+16/64 = +0.25\text{ BPW}$ ($8.25$, $4.25$, $3.25$, and $2.25\text{ BPW}$ for $8/4/3/2$-bit modes vs.\ $+0.125\text{ BPW}$ at $g{=}128$).

\subsection{Transcendental-Free Online SIMD/SIMT Decoder (5.0 MACs/weight)}
To eliminate \texttt{exp}/\texttt{SiLU} evaluations and preserve odd symmetry, the online decoder applies an odd quadratic de-compander followed by a full-rank $4{\times}4$ projection and inverse slice gain:
\begin{equation}
\tilde{z}_q = \hat{z}_q + c \odot \hat{z}_q \odot |\hat{z}_q|, \qquad
\hat{x}_q = \frac{W_{\text{dec}}\tilde{z}_q + b_{\text{dec}}}{s_{g,d}},
\label{eq:decode}
\end{equation}
where $c \in \mathbb{R}^4$, $W_{\text{dec}} \in \mathbb{R}^{4\times 4}$, and $b_{\text{dec}} \in \mathbb{R}^4$ total $24$ parameters per branch (initialized with $c{=}0$, Kaiming-uniform $W_{\text{dec}}$, and $b_{\text{dec}}{=}0$). Evaluating $\tilde{z}_q$ takes $1\text{ abs} + 1\text{ mul} + 1\text{ FMA}$ ($1.0\text{ MAC/weight}$), and $W_{\text{dec}}\tilde{z}_q$ takes $4.0\text{ MACs/weight}$ in \texttt{float4} SIMD registers, totaling exactly $5.0\text{ MACs/weight}$ with zero transcendentals and zero LUT lookups.

\subsection{Complete Offline Training Protocol and Hyperparameters}
Table~\ref{tab:hyperparams} specifies the complete training, quantization, and checkpointing hyperparameters used across all models. Each training step samples mini-batches of $512$ cubes per unit (capped at $32$ batches/unit/epoch on $0.5\text{B}$--$3.8\text{B}$ and $16$ batches/unit/epoch on \texttt{Mistral-7B}) and minimizes variance-normalized MSE $\mathcal{L}_u = \mathrm{MSE}(\hat{X}_u, X_u) / \max(\mathbb{E}[X_u^2], 10^{-8})$ so high-magnitude early layers cannot drown out deeper layers. A deterministic evenly strided validation slice ($\le 512$ cubes/unit) selects the lowest-NMSE checkpoint.

\begin{table}[t]
\caption{Complete offline training, quantization, and checkpointing hyperparameters for \texttt{3D-AE} and \texttt{3D-Fold}.}
\label{tab:hyperparams}
\centering
\scriptsize
\setlength{\tabcolsep}{4pt}
\resizebox{\linewidth}{!}{%
\begin{tabular}{ll|ll}
\toprule
Hyperparameter & Value & Hyperparameter & Value \\
\midrule
Cube geometry $(d, H_t, W_t)$ & $(2,8,8)$ \texttt{3D-AE}; $(d,8,8)$ \texttt{3D-Fold} & Optimizer / Weight decay & \texttt{AdamW} ($\beta{=}(0.9,0.999)$, wd $0.01$) \\
Encoder architecture & Bias-free $4{\to}32{\to}32{\to}4$, \texttt{SiLU} ($1{,}280$p) & Learning rate / Schedule & $2{\times}10^{-3}$, \texttt{CosineAnnealingLR} \\
Decoder architecture & $c{\in}\mathbb{R}^4$, $W_{\mathrm{dec}}{\in}\mathbb{R}^{4\times 4}$, $b_{\mathrm{dec}}{\in}\mathbb{R}^4$ ($24$p) & Gradient clipping & Global $\ell_2$ norm $\le 1.0$ \\
Initialization & Kaiming uniform $W$, $b_{\mathrm{dec}}{=}0$, $c{=}0$, $\alpha_{g,d}{=}0$ & Batch size / Batches per unit & $512$ cubes / $\le 32$ ($16$ on $7\text{B}$) \\
Loss objective & Unit-variance normalized MSE ($\mathcal{L}_u$) & Epochs & $20$ ($0.5\text{B}$--$3.8\text{B}$); $12$ (\texttt{Mistral-7B}) \\
Quantization / Scale group & STE Eq.~(\ref{eq:quant}), $g{=}64$ (\texttt{FP16} scales) & Offline clipping grid & $\{1.00,\ 0.92,\ 0.84\}$ (min block MSE) \\
Log-gain clamp & $\alpha_{g,d} \in [-8, 8]$ & Checkpoint selection & Lowest deterministic val NMSE ($\le 512$/unit) \\
\bottomrule
\end{tabular}%
}
\end{table}

\section{Bit-Packing Memory Layouts, Complexity, and Prototype Decode Kernels}
\label{sec:systems}

\subsection{Bit-Packing Memory Layouts}
\begin{figure}[t]
\centering
\includegraphics[width=\linewidth]{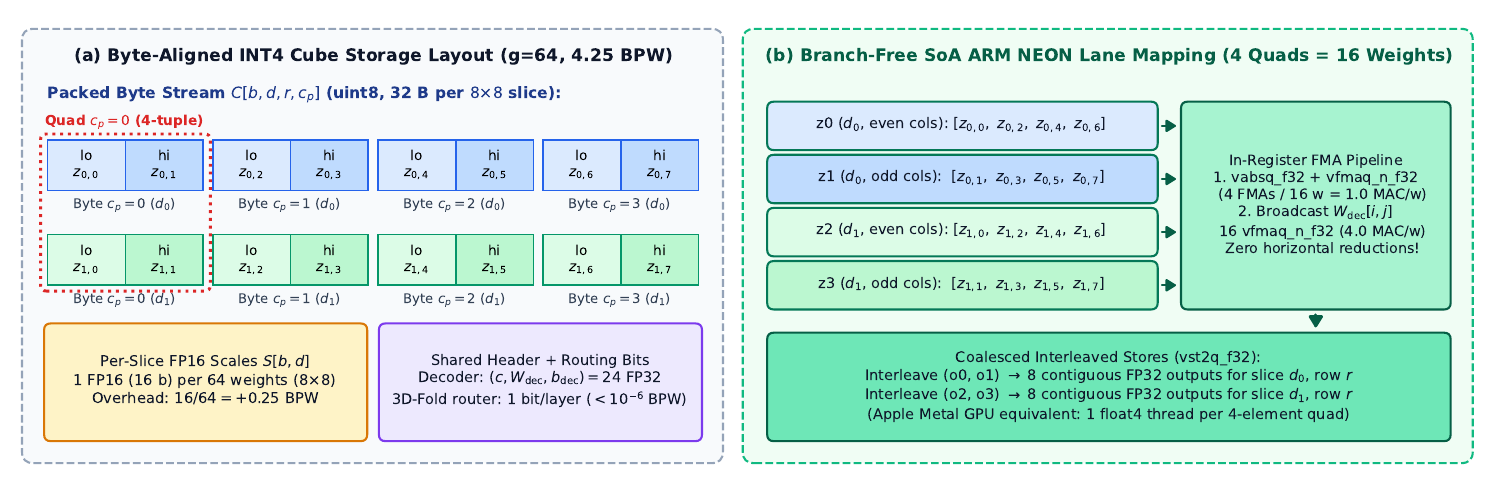}
\caption{(a) Exact byte-aligned \texttt{INT4} cube storage layout ($32\text{ B}$ codes + $2\text{ B}$ \texttt{FP16} scale per $8{\times}8$ slice, $4.25\text{ BPW}$). (b) Structure-of-Arrays (SoA) ARM NEON 128-bit lane mapping decoding $4$ quads ($16$ weights) per iteration with zero horizontal reductions.}
\label{fig:bitpack}
\end{figure}

Figure~\ref{fig:bitpack} details the exact on-disk and in-memory tensor layout for $b{=}4$ ($g{=}64$, $4.25\text{ BPW}$). For each cube $b$, depth slice $d$, row $r \in \{0..7\}$, and column-pair $c_p \in \{0..3\}$, two adjacent signed 4-bit latents $q_{2c_p}, q_{2c_p+1} \in [-8, 7]$ are shifted by $+8$ into $[0,15]$ and packed into a single byte $C[b,d,r,c_p] = (q_{2c_p}{+}8) \mid ((q_{2c_p+1}{+}8) \ll 4)$ (32 bytes per $8{\times}8$ slice). Per-slice \texttt{FP16} scales are stored contiguously as $S[b,d] \in \mathbb{R}^{N\times d}$ ($2$ bytes per $64$ weights, $+0.25\text{ BPW}$). A compact shared header holds the $24$ \texttt{FP32} decoder parameters ($96$ bytes/branch), per-slice inverse gains $g^{-1}_{g,d}$, and for \texttt{3D-Fold} a $1$-bit-per-layer routing bitmap (${<}10^{-6}\text{ BPW}$). For sub-$4$-bit modes, $b{=}2$ packs four $2$-bit unsigned codes per byte ($0..3$ shifted by $-1.5$), and $b{=}3$ packs eight $3$-bit unsigned codes across $3$ contiguous bytes ($0..7$ shifted by $-3.5$); $b{=}8$ stores native signed \texttt{int8} bytes directly.

\subsection{Arithmetic Complexity and Software Instruction Counts}
Table~\ref{tab:compute} compares decoder arithmetic and parameter footprint against dense MLP, 2D convolutional, vector-codebook, and microscaling codecs. Replacing dense or convolutional upsampling with our $4$-quad quadratic de-compander and $4{\times}4$ projection reduces decoder MACs by $25.6\times$ (to $5.0\text{ MACs/weight}$) with zero transcendentals and $24$ decoder weights per branch. Table~\ref{tab:sw_instr} compares software decompression instruction counts into \texttt{FP16}/\texttt{FP32} registers: unaligned $6$-bit \texttt{MXFP6} cross-byte extraction requires ${\sim}12$--$17$ instructions/weight, whereas byte-aligned \texttt{3D-AE}/\texttt{3D-Fold} execute ${\sim}9.5$--$11$ branch-free FMA/integer instructions/weight at $4.25\text{ BPW}$.

\begin{table}[t]
\caption{Decoder complexity compared to autoencoder, vector-codebook, and microscaling codecs.}
\label{tab:compute}
\centering
\scriptsize
\setlength{\tabcolsep}{4pt}
\resizebox{\linewidth}{!}{%
\begin{tabular}{lcccc}
\toprule
Method / Codec Family & Typical BPW & Decode MACs/w & Transcendentals / LUT & Codec Params \\
\midrule
Standard Dense MLP AE ($128{\to}128$) & $4.125$ & $128.0$ & \texttt{SiLU} / \texttt{GELU} & $65{,}920{+}$ \\
Standard 2D Conv/Deconv Weight AE & $4.125$--$8.00$ & $45$--$500$ & \texttt{SiLU} & $10\text{K}$--$50\text{K}$ \\
ResidualVQ / AQLM Codebook~\citep{egiazarian2024aqlm} & $2.0$--$4.0$ & $0$ ($+$ gather) & Per-layer LUT & $\propto L \cdot K$ \\
MXFP4 / MXFP6 / MXFP8~\citep{ocp2023mx} & $4.25$/$6.25$/$8.25$ & $0$ ($1$ mul+bitfield) & Exp./mantissa unpack & $0$ \\
3D-AE Linear Ablation (Ours, $d{=}2$) & $4.25$ & $4.0$ & None & $1{,}300 + L$ ($20$ dec) \\
\textbf{3D-AE Companded (Ours, $d{=}2$)} & $4.25$ & \textbf{5.0} & \textbf{None} & $1{,}304 + L$ ($24$ dec) \\
\textbf{3D-Fold Paired (Ours, $d{=}2,4$)} & $4.25$ & \textbf{5.0} & \textbf{None} & $2{,}608 + L(2d{+}1\text{b})$ ($24$/br) \\
\bottomrule
\end{tabular}%
}
\end{table}

\begin{table}[t]
\caption{Software decompression instruction count per weight into \texttt{FP16}/\texttt{FP32} registers.}
\label{tab:sw_instr}
\centering
\scriptsize
\setlength{\tabcolsep}{4pt}
\resizebox{\linewidth}{!}{%
\begin{tabular}{lccl}
\toprule
Format & BPW & SW Instr./w & Main Bottleneck \\
\midrule
MXFP8 (E5M2)~\citep{ocp2023mx} & $8.25$ & $\sim 3$--$4$ & Memory bandwidth ($8.25\text{ BPW}$) \\
MXFP8 (E4M3)~\citep{ocp2023mx} & $8.25$ & $\sim 9$--$12$ (ALU) & Subnormal/bias logic + $8.25\text{ BPW}$ \\
MXFP4 (E2M1)~\citep{ocp2023mx} & $4.25$ & $\sim 6$--$8$ & FP4 LUT / bit-twiddling \\
MXFP6 (E2M3/E3M2)~\citep{ocp2023mx} & $6.25$ & $\sim 12$--$17$ & Unaligned 6-bit cross-byte shifts + subnormal \\
\textbf{3D-AE / 3D-Fold (INT4, g=64)} & \textbf{4.25} & \textbf{$\sim 9.5$--$11$} & Branch-free FMA (0 LUTs, byte-aligned unpack) \\
\bottomrule
\end{tabular}%
}
\end{table}

\subsection{Hardware Kernel Pseudocode and Microbenchmarks}
Algorithms~\ref{alg:quad_decode} and~\ref{alg:neon_soa} present the scalar/GPU quad decode flow and the Structure-of-Arrays (SoA) ARM NEON vectorized loop. By loading four packed bytes from slice $d_0$ and four from $d_1$ per row, the NEON kernel packs even/odd columns into four \texttt{float32x4\_t} vectors, evaluates all $4$ quads ($16$ weights) in parallel using broadcast \texttt{vfmaq\_n\_f32} FMAs with zero horizontal reductions, and writes contiguous output rows via \texttt{vst2q\_f32}. On Apple Silicon (\texttt{arm64}, $d{=}4$, $b{=}4$, Table~\ref{tab:kernel_bench}), NEON achieves $6.18\times$--$8.03\times$ decode speedups ($6.01\times$--$7.24\times$ $B{=}1$ forward speedups) and Apple Metal achieves $10.99\times$--$13.75\times$ decode speedups ($7.96\times$--$12.90\times$ $B{=}1$ forward speedups) over eager PyTorch, matching eager outputs within $\le 9.31{\times}10^{-10}$ max error.

\paragraph{Hardware-Dependent Serving Integration.} End-to-end token-per-second throughput depends heavily on target hardware execution units and scheduling choices---such as fusing dequantization into GEMV registers at $B{=}1$ versus decoupling SIMD unpacking ahead of dedicated matrix engines (Apple AMX, ARMv9 \texttt{i8mm}/\texttt{SME}, or GPU Tensor Cores). Because our codec emits byte-aligned nibbles with a fixed, branch-free $5.0$-MAC dataflow, these serving schedules remain orthogonal backend choices for the systems programmer.

\begin{algorithm}[t]
\caption{Branch-Free Paired-Slice Quad Decode (\texttt{INT4}, $W_t{=}8$, Metal GPU: 1 thread/quad)}
\label{alg:quad_decode}
\scriptsize
\begin{tabular}{@{}r@{\;\;}l@{}}
\multicolumn{2}{@{}l}{\textbf{Input:} Packed byte codes $C[b,d,r,c_p]$, \texttt{FP16} scales $S[b,d]$, shared $(c, W_{\text{dec}}, b_{\text{dec}})$, inverse gains $g^{-1}_{d}$} \\
1: & \textbf{for all} cube $b$, pair $(d_0,d_1){=}(2p,2p{+}1)$, row $r{\in}\{0..7\}$, col-pair $c_p{\in}\{0..3\}$ \textbf{in parallel do} \\
2: & \quad Load bytes $u_0 \gets C[b, d_0, r, c_p]$,\; $u_1 \gets C[b, d_1, r, c_p]$; fetch scales $s_0 \gets \mathrm{fp32}(S[b, d_0])$, $s_1 \gets \mathrm{fp32}(S[b, d_1])$ \\
3: & \quad Unpack nibbles: $\hat{z}_0{\gets}((u_0\,\&\,15){-}8)s_0$,\; $\hat{z}_1{\gets}((u_0{\gg}4){-}8)s_0$,\; $\hat{z}_2{\gets}((u_1\,\&\,15){-}8)s_1$,\; $\hat{z}_3{\gets}((u_1{\gg}4){-}8)s_1$ \\
4: & \quad \textbf{if} companding enabled \textbf{then} $\tilde{z}_k \gets \mathrm{fma}(c_k,\; \hat{z}_k \cdot |\hat{z}_k|,\; \hat{z}_k)$ \quad $\forall k{\in}\{0..3\}$ \\
5: & \quad Project $o_i \gets \big(b_{\text{dec},i} + \sum_{j=0}^{3} W_{\text{dec},i,j}\tilde{z}_j\big)\cdot g^{-1}_{d_{\lfloor i/2\rfloor}}$ for $i{\in}\{0..3\}$ \\
6: & \quad Store coalesced $(o_0,o_1)\to\hat{X}[b,d_0,r,2c_p:2c_p{+}1]$ and $(o_2,o_3)\to\hat{X}[b,d_1,r,2c_p:2c_p{+}1]$ \\
7: & \textbf{end for}
\end{tabular}
\end{algorithm}

\begin{algorithm}[t]
\caption{Structure-of-Arrays (SoA) ARM NEON Vectorized Row Decode (4 Quads = 16 Weights / Iteration)}
\label{alg:neon_soa}
\scriptsize
\begin{tabular}{@{}r@{\;\;}l@{}}
\multicolumn{2}{@{}l}{\textbf{Input:} 4-byte row pointers $p_0 \gets \&C[b,d_0,r,0]$, $p_1 \gets \&C[b,d_1,r,0]$; pre-scaled $W'_{i,j} = W_{\mathrm{dec},i,j}\cdot g^{-1}_{d_{\lfloor i/2\rfloor}}$, $b'_i = b_{\mathrm{dec},i}\cdot g^{-1}_{d_{\lfloor i/2\rfloor}}$} \\
1: & Unpack $p_0[0..3]$ into SoA vectors $\mathbf{z}_0, \mathbf{z}_1 \in \texttt{float32x4\_t}$ (even/odd cols of $d_0$) multiplied by \texttt{vdupq\_n\_f32}($s_0$) \\
2: & Unpack $p_1[0..3]$ into SoA vectors $\mathbf{z}_2, \mathbf{z}_3 \in \texttt{float32x4\_t}$ (even/odd cols of $d_1$) multiplied by \texttt{vdupq\_n\_f32}($s_1$) \\
3: & \textbf{for} $k \in \{0,1,2,3\}$ \textbf{do}\; $\tilde{\mathbf{z}}_k \gets \texttt{vfmaq\_n\_f32}(\mathbf{z}_k,\ \texttt{vmulq\_f32}(\mathbf{z}_k, \texttt{vabsq\_f32}(\mathbf{z}_k)),\ c_k)$ \hfill $\triangleright$ $1.0\text{ MAC/w}$ \\
4: & \textbf{for} $i \in \{0,1,2,3\}$ \textbf{do}\; $\mathbf{o}_i \gets \texttt{vdupq\_n\_f32}(b'_i)$;\; \textbf{for} $j{\in}\{0..3\}$ \textbf{do} $\mathbf{o}_i \gets \texttt{vfmaq\_n\_f32}(\mathbf{o}_i, \tilde{\mathbf{z}}_j, W'_{i,j})$ \hfill $\triangleright$ $4.0\text{ MAC/w}$ \\
5: & \texttt{vst2q\_f32}($\&\hat{X}[b,d_0,r,0], \{\mathbf{o}_0, \mathbf{o}_1\}$);\; \texttt{vst2q\_f32}($\&\hat{X}[b,d_1,r,0], \{\mathbf{o}_2, \mathbf{o}_3\}$) \hfill $\triangleright$ coalesced 8-wide stores \\
\end{tabular}
\end{algorithm}

\begin{table}[t]
\caption{Measured Apple Silicon (\texttt{arm64}) kernel speedup over PyTorch eager decoding ($d{=}4$, $b{=}4$, $\le 9.31{\times}10^{-10}$ max error).}
\label{tab:kernel_bench}
\centering
\scriptsize
\begin{tabular}{lcccc}
\toprule
Layer Shape & Backend & Eager / Kernel (ms) & Decode Speedup & $B{=}1$ Fwd Speedup \\
\midrule
$896 \times 896$ / $4864 \times 896$ & NEON (CPU) & $6.188/0.853$ \;|\; $40.026/4.984$ & \textbf{7.25$\times$} \;|\; \textbf{8.03$\times$} & $7.24\times$ \;|\; $6.42\times$ \\
$2048 \times 2048$ / $11008 \times 2048$ & NEON (CPU) & $34.868/4.531$ \;|\; $166.551/26.940$ & \textbf{7.70$\times$} \;|\; \textbf{6.18$\times$} & $6.06\times$ \;|\; $6.01\times$ \\
$3072 \times 3072$ & NEON (CPU) & $70.368$ / $10.907$ & \textbf{6.45$\times$} & $6.17\times$ \\
\midrule
$896 \times 896$ / $4864 \times 896$ & Metal (MPS) & $3.213/0.284$ \;|\; $22.836/1.818$ & \textbf{11.31$\times$} \;|\; \textbf{12.56$\times$} & $7.96\times$ \;|\; $10.35\times$ \\
$2048 \times 2048$ / $11008 \times 2048$ & Metal (MPS) & $23.577/1.715$ \;|\; $123.863/10.399$ & \textbf{13.75$\times$} \;|\; \textbf{11.91$\times$} & $12.84\times$ \;|\; $10.83\times$ \\
$3072 \times 3072$ & Metal (MPS) & $52.130$ / $4.744$ & \textbf{10.99$\times$} & $12.90\times$ \\
\bottomrule
\end{tabular}
\end{table}

\section{Experiments and Multi-Scale Evaluation ($0.5\text{B}$--$7.24\text{B}$)}
\label{sec:experiments}
\paragraph{Metrics and Setup.} \textbf{BPW} reports effective bits per weight including \texttt{FP16} scales, shared codec weights, and routing bits. \textbf{Mean SNR (dB)} averages $10\log_{10}(\|W\|_2^2 / \|W - \hat{W}\|_2^2)$ across all quantized attention and MLP linear layers. \textbf{Wiki2/C4 PPL} denote strided sliding-window next-token perplexity (window $1{,}024$, stride $512$) on \texttt{WikiText-2} and \texttt{C4}. Output fidelity vs.\ \texttt{FP16-Reference} is measured via token-averaged forward \textbf{Mean KL} $\mathrm{KL}(P_{\mathrm{FP16}}\|P_{\mathrm{comp}})$ and greedy \textbf{Top-1 (\%)} agreement. All runs executed on an Apple Silicon M4 system ($24\text{ GB}$ unified memory; full compute budget and an initial $96$-layer attention-only validation achieving $19.51\text{ dB}$ SNR and $87.88\%$ Top-1 at $4.13\text{ BPW}$ appear in Appendices~\ref{app:snr} and~\ref{app:repro}).

\subsection{Full-Model Baselines, Ablations, Depth Sweep, and Three-Seed Stability (\texttt{Qwen2.5-0.5B})}
\label{sec:depth_sweep}
Table~\ref{tab:qwen05b_full} benchmarks all $168$ linear layers of \texttt{Qwen/Qwen2.5-0.5B} against scalar \texttt{GroupRTN}, calibration-based \texttt{AWQStyle}~\citep{lin2024awq} and \texttt{GPTQStyle}~\citep{frantar2023gptq}, rotated \texttt{Hadamard-INT4}~\citep{tseng2024quipsharp,ashkboos2024quarot}, OCP \texttt{MXFP8/6/4}~\citep{ocp2023mx}, and \texttt{ResidualVQ}~\citep{egiazarian2024aqlm}, alongside component ablations.

\textbf{Results at $4.25\text{ BPW}$.} \texttt{3D-AE-INT4-g64} attains $19.66\text{ dB}$ SNR and $15.137$ Wiki2 PPL ($23.052$ C4), beating all calibration-free, rotation-free baselines: \texttt{GroupRTN-INT4-g64} ($18.59\text{ dB}$, $15.435$), \texttt{MXFP4} ($18.57\text{ dB}$, $15.547$), and \texttt{ResidualVQ} ($18.01\text{ dB}$, $870.221$). Calibration-assisted \texttt{AWQStyle}/\texttt{GPTQStyle} ($14.487$/$14.314$) and rotated \texttt{Hadamard-INT4} ($14.872$) achieve lower perplexity using activation data or online rotations.

\textbf{Bitwidth Scaling, Ablations, and Fold Depth.} At $8.25\text{ BPW}$, \texttt{3D-AE-INT8-g64} matches \texttt{FP16} ($12.685$ vs.\ $12.673$ PPL; $98.22\%$ Top-1). At $3.25\text{ BPW}$, \texttt{3D-AE-INT3-g64} nearly halves perplexity vs.\ \texttt{GroupRTN-INT3-g128} ($314.485$ vs.\ $597.352$), while $2$-bit uniform coding collapses without QAT/Hessian tuning. Every design component matters at $4$ bits: removing quadratic companding (\texttt{NoCompand}) drops SNR to $18.87\text{ dB}$ ($15.776$ PPL); coarsening to $g{=}128$ drops SNR to $19.04\text{ dB}$ ($15.246$ PPL); and disabling cross-layer pairing ($d{=}1$) lowers SNR ($19.47\text{ dB}$, $15.215$ PPL) and slows training ($374.1\text{ s}$ vs.\ $287.1\text{ s}$). Sweeping \texttt{3D-Fold} depths $d \in \{2,4,6\}$ (Table~\ref{tab:depth_sweep}) shows $d{=}2$ ($15.061$ PPL) and $d{=}4$ ($14.994$ PPL) both improve over \texttt{MXFP4}, \texttt{GroupRTN}, and \texttt{3D-AE} at $4.250\text{ BPW}$, whereas $d{=}6$ incurs boundary-padding bloat ($4.305\text{ BPW}$, $15.603$ PPL).

\textbf{Multi-Seed Training Stability.} Table~\ref{tab:multiseed} evaluates three independent random seeds ($\{42, 123, 777\}$) of \texttt{3D-AE-INT4-g64} and \texttt{3D-Fold-d4-INT4-g64} on \texttt{Qwen2.5-0.5B}. Both methods show tight cross-seed consistency: SNR varies by only $\pm 0.02\text{ dB}$, Wiki2 PPL stays strictly below \texttt{MXFP4} ($15.547$) and \texttt{GroupRTN} ($15.435$) by ${>}3\sigma$ ($14.991{\pm}0.135$ and $14.939{\pm}0.155$), and \texttt{3D-AE} retains $53.63{\pm}0.33\%$ six-task zero-shot accuracy across seeds.

\begin{table}[t]
\caption{Full-model quantization and ablation comparison on \texttt{Qwen/Qwen2.5-0.5B} ($168$ linear layers).}
\label{tab:qwen05b_full}
\centering
\scriptsize
\begin{tabular}{lcccccc}
\toprule
Method & BPW $\downarrow$ & SNR (dB) $\uparrow$ & Wiki2 PPL $\downarrow$ & C4 PPL $\downarrow$ & Mean KL $\downarrow$ & Top-1 (\%) $\uparrow$ \\
\midrule
FP16-Reference & 16.00 & $\infty$ & 12.673 & 19.810 & -- & -- \\
GroupRTN-INT8-g128 & 8.12 & 42.73 & 12.676 & 19.815 & 0.0026 & 97.25 \\
\textbf{3D-AE-INT8-g64} & 8.25 & 43.84 & 12.685 & 19.817 & 0.0028 & 98.22 \\
MXFP8-E4M3-g32 & 8.25 & 30.40 & 12.832 & 19.922 & 0.0448 & 93.05 \\
MXFP6-E2M3-g32 & 6.25 & 30.78 & 12.802 & 19.946 & 0.0456 & 91.11 \\
\midrule
GroupRTN-INT4-g128 & 4.12 & 17.59 & 17.648 & 28.034 & 0.3910 & 68.98 \\
GroupRTN-INT4-g64 & 4.25 & 18.59 & 15.435 & 24.049 & 0.2740 & 75.77 \\
AWQStyle-INT4-g64 & 4.26 & 17.72 & 14.487 & 22.057 & 0.1667 & 80.61 \\
GPTQStyle-INT4-g64 & 4.25 & 16.09 & 14.314 & 22.494 & 0.1022 & 88.05 \\
Hadamard-INT4-g64 & 4.25 & 19.40 & 14.872 & 22.873 & 0.2639 & 74.80 \\
MXFP4-E2M1-g32 & 4.25 & 18.57 & 15.547 & 23.265 & 0.2938 & 73.99 \\
ResidualVQ-4b-b4 & 4.02 & 18.01 & 870.221 & 883.318 & 4.4264 & 9.85 \\
\textbf{3D-AE-INT4-g64} & 4.25 & \textbf{19.66} & 15.137 & 23.052 & 0.2833 & 73.67 \\
3D-AE-INT4-g128 (ablation) & 4.13 & 19.04 & 15.246 & 23.528 & 0.2965 & 72.86 \\
3D-AE-INT4-g128-d1 (no pairing) & 4.13 & 19.47 & 15.215 & 22.809 & 0.2638 & 74.64 \\
3D-AE-INT4-g128-NoCompand & 4.13 & 18.87 & 15.776 & 23.972 & 0.3435 & 68.82 \\
\midrule
GroupRTN-INT3-g128 & 3.12 & 11.42 & 597.352 & 565.473 & 3.4665 & 18.42 \\
\textbf{3D-AE-INT3-g64} & 3.25 & 13.96 & 314.485 & 440.343 & 3.2814 & 21.32 \\
GroupRTN-INT2-g128 & 2.12 & 3.61 & $6.41{\times}10^{5}$ & $6.68{\times}10^{5}$ & 10.3869 & 0.00 \\
\textbf{3D-AE-INT2-g64} & 2.25 & 8.43 & $2.67{\times}10^{6}$ & $3.56{\times}10^{6}$ & 11.4032 & 0.00 \\
\bottomrule
\end{tabular}
\end{table}

\begin{table}[t]
\caption{Intra-layer self-folding depth sweep ($d \in \{2,4,6\}$) on \texttt{Qwen/Qwen2.5-0.5B} ($168$ layers).}
\label{tab:depth_sweep}
\centering
\scriptsize
\begin{tabular}{lccccccc}
\toprule
Method & Row / Col & BPW $\downarrow$ & SNR (dB) $\uparrow$ & Wiki2 PPL $\downarrow$ & C4 PPL $\downarrow$ & Mean KL $\downarrow$ & Top-1 (\%) $\uparrow$ \\
\midrule
FP16-Reference & -- & 16.00 & $\infty$ & 12.673 & 19.810 & -- & -- \\
MXFP4-E2M1-g32 & -- & 4.25 & 18.57 & 15.547 & 23.265 & 0.2938 & 73.99 \\
3D-AE-INT4-g64 & -- & 4.25 & 19.66 & 15.134 & 22.987 & \textbf{0.2753} & \textbf{77.22} \\
\textbf{3D-Fold-d2-auto-INT4-g64} & 136 / 32 & 4.250 & 19.75 & 15.061 & \textbf{22.957} & 0.2940 & 73.51 \\
\textbf{3D-Fold-d4-auto-INT4-g64} & 117 / 51 & 4.250 & \textbf{19.77} & \textbf{14.994} & 23.415 & 0.2778 & 72.37 \\
3D-Fold-d6-auto-INT4-g64 & 146 / 22 & 4.305 & 19.76 & 15.603 & 23.967 & 0.3429 & 69.14 \\
\bottomrule
\end{tabular}
\end{table}

\begin{table}[t]
\caption{Three-seed training stability (seeds $\{42, 123, 777\}$, mean $\pm$ sample std) on \texttt{Qwen/Qwen2.5-0.5B} ($N{=}300$/task zero-shot).}
\label{tab:multiseed}
\centering
\scriptsize
\begin{tabular}{lcccccc}
\toprule
Method ($4.25\text{ BPW}$) & SNR (dB) $\uparrow$ & Wiki2 PPL $\downarrow$ & C4 PPL $\downarrow$ & Mean KL $\downarrow$ & Top-1 (\%) $\uparrow$ & 6-Task ZS (\%) $\uparrow$ \\
\midrule
\textbf{3D-AE-INT4-g64} & $19.69 \pm 0.02$ & $14.991 \pm 0.135$ & $23.119 \pm 0.171$ & $0.2428 \pm 0.0060$ & $74.21 \pm 0.59$ & $53.63 \pm 0.33$ \\
\textbf{3D-Fold-d4-INT4-g64} & $19.74 \pm 0.02$ & $14.939 \pm 0.155$ & $23.169 \pm 0.078$ & $0.2433 \pm 0.0041$ & $74.30 \pm 0.70$ & $53.24 \pm 1.48$ \\
\bottomrule
\end{tabular}
\end{table}

\subsection{Complete Six-Model Evaluation ($0.5\text{B}$--$3.8\text{B}$) Across All Data-Free and Rotation Baselines}
Table~\ref{tab:models_all} compares \texttt{3D-AE} and \texttt{3D-Fold} ($d \in \{2,4\}$) against \texttt{FP16}, \texttt{MXFP8/6/4}, \texttt{GroupRTN-INT4-g64}, and \texttt{Hadamard-INT4-g64} across six $0.5\text{B}$--$3.8\text{B}$ LLMs.
\begin{itemize}
    \item \textbf{Uniform SNR superiority across every architecture:} At $4.25\text{ BPW}$, \texttt{3D-AE} ($19.66$--$20.41\text{ dB}$) and \texttt{3D-Fold} ($19.75$--$20.47\text{ dB}$) outperform \texttt{MXFP4} ($18.57$--$18.76\text{ dB}$) by $+1.09$--$1.76\text{ dB}$, \texttt{GroupRTN-INT4-g64} ($18.59$--$19.21\text{ dB}$) by $+0.94$--$1.36\text{ dB}$, and \texttt{Hadamard-INT4-g64} ($19.37$--$19.40\text{ dB}$) by $+0.26$--$1.10\text{ dB}$ on every single model.
    \item \textbf{Dominance on \texttt{Qwen2.5} ($0.5\text{B}/1.5\text{B}/3\text{B}$) and recovery on \texttt{Phi-3.5-mini}:} On \texttt{Qwen2.5-1.5B}, \texttt{3D-Fold-d2} ($9.813$ Wiki2, $16.025$ C4) beats \texttt{MXFP4} ($10.008$), \texttt{GroupRTN} ($10.126$), and \texttt{Hadamard} ($9.950$). On \texttt{Qwen2.5-3B}, \texttt{3D-Fold-d4} ($8.387$ Wiki2, $14.202$ C4, $84.01\%$ Top-1) beats \texttt{MXFP4} ($8.476$), \texttt{GroupRTN} ($9.434$, $-1.05$ PPL), and \texttt{Hadamard} ($9.568$, $-1.18$ PPL). On fused-projection \texttt{Phi-3.5-mini-instruct}, \texttt{3D-Fold-d4} cuts Wiki2 PPL by $-2.62$ over \texttt{3D-AE} ($9.330 \to 6.714$, Top-1 $55.30\% \to 76.36\%$), beating \texttt{Hadamard} ($6.846$ PPL, $75.09\%$ Top-1) and closely tracking \texttt{MXFP4} ($6.584$) and \texttt{GroupRTN} ($6.542$).
    \item \textbf{Honest baseline tradeoffs:} On \texttt{TinyLlama-1.1B} and \texttt{SmolLM2-1.7B}, \texttt{3D-AE} outperforms \texttt{MXFP4} on \texttt{SmolLM2-1.7B} ($10.256$ vs.\ $11.324$ PPL, $+5.10\%$ Top-1) and beats \texttt{Hadamard-INT4} on \texttt{TinyLlama-1.1B} ($9.058$ vs.\ $9.110$ PPL, $83.05\%$ vs.\ $81.46\%$ Top-1), while plain \texttt{GroupRTN-INT4-g64} attains lower perplexity on those two models ($8.828$ and $9.265$) despite lower reconstruction SNR ($19.00$ and $19.14\text{ dB}$), reflecting the fact that weight-only MSE does not weight outlier output channels by activation salience.
\end{itemize}

\begin{table}[t]
\caption{Full-model quantization comparisons across six $0.5\text{B}$--$3.8\text{B}$ LLMs (all attention and MLP linear modules; checkpointed Row/Col routing counts shown for \texttt{3D-Fold}). Best $4.25\text{ BPW}$ value per model in bold.}
\label{tab:models_all}
\centering
\scriptsize
\setlength{\tabcolsep}{3.5pt}
\resizebox{\linewidth}{!}{%
\begin{tabular}{llccccccc}
\toprule
Model & Method & Row / Col & BPW $\downarrow$ & SNR (dB) $\uparrow$ & Wiki2 PPL $\downarrow$ & C4 PPL $\downarrow$ & Mean KL $\downarrow$ & Top-1 (\%) $\uparrow$ \\
\midrule
Qwen2.5-0.5B & FP16 / MXFP8 / MXFP6 & -- & 16 / 8.25 / 6.25 & $\infty$ / 30.40 / 30.78 & 12.673 / 12.832 / 12.802 & 19.810 / 19.922 / 19.946 & -- / 0.0448 / 0.0456 & -- / 93.05 / 91.11 \\
 & MXFP4-E2M1-g32 & -- & 4.25 & 18.57 & 15.547 & 23.265 & 0.2938 & 73.99 \\
 & GroupRTN-INT4-g64 & -- & 4.25 & 18.59 & 15.435 & 24.049 & 0.2740 & 75.77 \\
 & Hadamard-INT4-g64 & -- & 4.25 & 19.40 & \textbf{14.872} & \textbf{22.873} & \textbf{0.2639} & 74.80 \\
 & \textbf{3D-AE-INT4-g64} / INT2 & -- & 4.25 / 2.25 & 19.66 / 8.47 & 15.134 / $7.15{\times}10^5$ & 22.987 / $1.19{\times}10^6$ & 0.2753 / 11.33 & \textbf{77.22} / 1.13 \\
 & \textbf{3D-Fold-d2} / \textbf{d4} (INT4-g64) & 136/32 \;|\; 117/51 & 4.25 & 19.75 / \textbf{19.77} & 15.061 / 14.994 & 22.957 / 23.415 & 0.2940 / 0.2778 & 73.51 / 72.37 \\
\midrule
TinyLlama-1.1B & FP16 / MXFP8 / MXFP6 & -- & 16 / 8.25 / 6.25 & $\infty$ / 30.53 / 30.88 & 8.315 / 8.355 / 8.349 & 9.870 / 9.923 / 9.894 & -- / 0.0113 / 0.0115 & -- / 96.15 / 96.87 \\
 & MXFP4-E2M1-g32 & -- & 4.25 & 18.70 & 8.965 & 10.853 & 0.1166 & 82.76 \\
 & GroupRTN-INT4-g64 & -- & 4.25 & 19.00 & \textbf{8.828} & \textbf{10.497} & \textbf{0.0981} & \textbf{85.30} \\
 & Hadamard-INT4-g64 & -- & 4.25 & 19.39 & 9.110 & 10.961 & 0.1505 & 81.46 \\
 & \textbf{3D-AE-INT4-g64} / INT2 & -- & 4.25 / 2.25 & 19.97 / 8.31 & 9.058 / $4.50{\times}10^4$ & 11.123 / $4.53{\times}10^4$ & 0.1582 / 8.49 & 83.05 / 0.00 \\
 & 3D-Fold-d2 / d4 (INT4-g64) & 103/51 \;|\; 122/32 & 4.25 & 20.04 / \textbf{20.05} & 9.412 / 9.744 & 11.475 / 11.963 & 0.2049 / 0.2509 & 78.21 / 75.78 \\
\midrule
Qwen2.5-1.5B & FP16 / MXFP8 / MXFP6 & -- & 16 / 8.25 / 6.25 & $\infty$ / 30.40 / 30.81 & 8.912 / 8.966 / 8.960 & 14.854 / 14.937 / 14.953 & -- / 0.0209 / 0.0166 & -- / 94.51 / 94.83 \\
 & MXFP4-E2M1-g32 & -- & 4.25 & 18.60 & 10.008 & 16.522 & 0.1920 & 79.81 \\
 & GroupRTN-INT4-g64 & -- & 4.25 & 18.83 & 10.126 & 16.492 & \textbf{0.1865} & 79.47 \\
 & Hadamard-INT4-g64 & -- & 4.25 & 19.39 & 9.950 & 16.079 & 0.1897 & 81.65 \\
 & \textbf{3D-AE-INT4-g64} / INT2 & -- & 4.25 / 2.25 & 19.94 / 8.57 & 9.956 / $4.04{\times}10^3$ & 16.392 / $7.25{\times}10^3$ & 0.2045 / 6.34 & \textbf{81.91} / 3.07 \\
 & \textbf{3D-Fold-d2} / \textbf{d4} (INT4-g64) & 43/153 \;|\; 57/139 & 4.25 & \textbf{20.15} / 20.05 & \textbf{9.813} / 9.829 & \textbf{16.025} / 16.102 & 0.1896 / 0.2152 & 80.94 / 79.81 \\
\midrule
SmolLM2-1.7B & FP16 / MXFP8 / MXFP6 & -- & 16 / 8.25 / 6.25 & $\infty$ / 30.41 / 30.89 & 7.845 / 7.988 / 7.923 & 12.590 / 12.811 / 12.738 & -- / 0.0398 / 0.1184 & -- / 90.42 / 93.97 \\
 & MXFP4-E2M1-g32 & -- & 4.25 & 18.66 & 11.324 & 17.158 & 0.5372 & 66.15 \\
 & GroupRTN-INT4-g64 & -- & 4.25 & 19.14 & \textbf{9.265} & \textbf{14.520} & \textbf{0.1828} & \textbf{78.73} \\
 & Hadamard-INT4-g64 & -- & 4.25 & 19.37 & 9.906 & 15.211 & 0.3417 & 73.79 \\
 & \textbf{3D-AE-INT4-g64} / INT2 & -- & 4.25 / 2.25 & 20.41 / 8.64 & 10.256 / $5.76{\times}10^5$ & 16.047 / $2.11{\times}10^5$ & 0.3655 / 9.59 & 71.25 / 1.24 \\
 & \textbf{3D-Fold-d2} / d4 (INT4-g64) & 142/26 \;|\; 126/42 & 4.25 & 20.42 / \textbf{20.43} & 10.840 / 12.320 & 16.615 / 20.385 & 0.4722 / 0.4347 & 69.86 / 70.48 \\
\midrule
Qwen2.5-3B & FP16 / MXFP8 / MXFP6 & -- & 16 / 8.25 / 6.25 & $\infty$ / 30.34 / 30.81 & 7.692 / 7.717 / 7.723 & 13.368 / 13.430 / 13.423 & -- / 0.0118 / 0.0130 & -- / 94.51 / 95.32 \\
 & MXFP4-E2M1-g32 & -- & 4.25 & 18.57 & 8.476 & 14.285 & 0.2235 & 80.61 \\
 & GroupRTN-INT4-g64 & -- & 4.25 & 18.86 & 9.434 & 14.708 & 0.2106 & 78.57 \\
 & Hadamard-INT4-g64 & -- & 4.25 & 19.40 & 9.568 & 15.188 & 0.3104 & 76.17 \\
 & 3D-AE-INT4-g64 / INT2 & -- & 4.25 / 2.25 & 19.96 / 8.51 & 9.064 / $5.58{\times}10^4$ & 15.257 / $6.88{\times}10^4$ & 0.2750 / 8.74 & 78.03 / 0.00 \\
 & \textbf{3D-Fold-d2} / \textbf{d4} (INT4-g64) & 32/220 \;|\; 218/34 & 4.25 & \textbf{20.22} / 20.19 & 8.394 / \textbf{8.387} & 14.312 / \textbf{14.202} & 0.1782 / \textbf{0.1671} & 81.10 / \textbf{84.01} \\
\midrule
Phi-3.5-mini & FP16 / MXFP8 / MXFP6 & -- & 16 / 8.25 / 6.25 & $\infty$ / 30.54 / 30.95 & 5.758 / 5.807 / 5.806 & 9.818 / 9.859 / 9.874 & -- / 0.0120 / 0.0159 & -- / 95.99 / 95.70 \\
 & MXFP4-E2M1-g32 & -- & 4.25 & 18.76 & 6.584 & \textbf{10.718} & 0.2256 & 77.51 \\
 & GroupRTN-INT4-g64 & -- & 4.25 & 19.21 & \textbf{6.542} & 10.789 & \textbf{0.2029} & \textbf{79.65} \\
 & Hadamard-INT4-g64 & -- & 4.25 & 19.37 & 6.846 & 11.212 & 0.2817 & 75.09 \\
 & 3D-AE-INT4-g64 / INT2 & -- & 4.25 / 2.25 & 20.21 / 8.69 & 9.330 / $3.60{\times}10^6$ & 14.332 / $3.41{\times}10^6$ & 0.9597 / 11.98 & 55.30 / 0.29 \\
 & 3D-Fold-d2 / \textbf{d4} (INT4-g64) & 89/39 \;|\; 67/61 & 4.25 & 20.42 / \textbf{20.47} & 8.882 / 6.714 & 16.160 / 11.096 & 0.6964 / 0.2844 & 68.34 / 76.36 \\
\bottomrule
\end{tabular}%
}
\end{table}

\subsection{Scaling to 7B Parameters: \texttt{Mistral-7B-v0.1} Study}
\label{sec:mistral7b}
To verify scalability beyond $3.8\text{B}$ parameters within our $24\text{ GB}$ unified-memory budget, Table~\ref{tab:mistral7b} evaluates all $224$ attention and MLP linear layers of \texttt{mistralai/Mistral-7B-v0.1} ($7.24\text{B}$ parameters, $32{,}768$ \texttt{WikiText-2} tokens and $32$ \texttt{C4} documents) across \texttt{FP16}, \texttt{MXFP4}, \texttt{GroupRTN-INT4-g64}, \texttt{Hadamard-INT4-g64}, zero-shot transferred codecs from \texttt{Qwen2.5-0.5B} ($14.5\times$ scale jump, $0$ training steps), and natively trained \texttt{3D-AE} and \texttt{3D-Fold-d4} ($12$ epochs, $16$ batches/unit).

At $7.24\text{B}$ scale, \textbf{\texttt{3D-Fold-d4-INT4-g64}} achieves the \textbf{highest reconstruction SNR ($20.07\text{ dB}$, $+1.45\text{ dB}$ over \texttt{MXFP4})}, the \textbf{lowest \texttt{C4} perplexity ($8.844$)}, and the \textbf{highest Top-1 agreement ($89.94\%$)} of any $4.25\text{ BPW}$ method, while matching \texttt{GroupRTN} within $0.008$ on \texttt{WikiText-2} ($5.202$ vs.\ $5.194$) and beating both \texttt{MXFP4} ($5.266$) and \texttt{Hadamard-INT4} ($5.238$). Remarkably, even \textbf{zero-shot transferred \texttt{Transfer-3D-Fold-d4}} (trained once on $0.5\text{B}$ \texttt{Qwen2.5-0.5B} with zero gradient updates on \texttt{Mistral-7B}) attains $19.99\text{ dB}$ SNR, $5.217$ Wiki2 PPL, $8.893$ C4 PPL, and $88.56\%$ Top-1---outperforming both \texttt{MXFP4} and \texttt{Hadamard-INT4} across every metric at $7\text{B}$ scale without any target-model training.

\begin{table}[t]
\caption{7B-scale evaluation on \texttt{mistralai/Mistral-7B-v0.1} ($7.24\text{B}$ params, $224$ linear layers, $32{,}768$ WikiText-2 tokens and $32$ C4 docs). Zero-shot transfer rows reuse the frozen $1{,}304$/$2{,}608$-param codec trained only on \texttt{Qwen2.5-0.5B} ($0$ training epochs).}
\label{tab:mistral7b}
\centering
\scriptsize
\setlength{\tabcolsep}{4pt}
\resizebox{\linewidth}{!}{%
\begin{tabular}{lccccccc}
\toprule
Method & Row / Col & BPW $\downarrow$ & SNR (dB) $\uparrow$ & Wiki2 PPL $\downarrow$ & C4 PPL $\downarrow$ & Mean KL $\downarrow$ & Top-1 (\%) $\uparrow$ \\
\midrule
FP16-Reference & -- & 16.00 & $\infty$ & 5.033 & 8.664 & -- & -- \\
MXFP4-E2M1-g32 & -- & 4.25 & 18.62 & 5.266 & 8.924 & 0.0596 & 88.23 \\
GroupRTN-INT4-g64 & -- & 4.25 & 19.05 & \textbf{5.194} & 8.879 & \textbf{0.0439} & 89.58 \\
Hadamard-INT4-g64 & -- & 4.25 & 19.38 & 5.238 & 8.945 & 0.0601 & 88.10 \\
\midrule
Transfer-3D-AE-INT4-g64 (0-shot, $0.5\text{B}{\to}7\text{B}$) & -- & 4.25 & 19.95 & 5.243 & 8.940 & 0.0499 & 89.39 \\
Transfer-3D-Fold-d4-INT4-g64 (0-shot, $0.5\text{B}{\to}7\text{B}$) & 222 / 2 & 4.25 & 19.99 & 5.217 & 8.893 & 0.0537 & 88.56 \\
\textbf{3D-AE-INT4-g64} (native, 12 ep) & -- & 4.25 & 20.06 & 5.212 & 8.925 & 0.0552 & 87.85 \\
\textbf{3D-Fold-d4-auto-INT4-g64} (native, 12 ep) & 191 / 33 & 4.25 & \textbf{20.07} & 5.202 & \textbf{8.844} & 0.0461 & \textbf{89.94} \\
\bottomrule
\end{tabular}%
}
\end{table}

\subsection{Zero-Shot Cross-Model Codec Transfer ($0.5\text{B} \to 1.1\text{B}$--$7.24\text{B}$)}
\label{sec:transfer}
Because our codec has only $1{,}304$ shared parameters (\texttt{3D-AE}) or $2{,}608$ (\texttt{3D-Fold}) operating on local $4$-tuples, a natural question is whether it must be retrained per model. Table~\ref{tab:transfer} tests strict zero-shot transfer: we take the frozen codec trained once on \texttt{Qwen2.5-0.5B}, set unit layer gains ($s_{g,d}{=}1.0$, zero gradient steps), and compress six completely unseen LLMs ($1.1\text{B}$--$7.24\text{B}$) in a single forward pass.

Zero-shot transfer succeeds dramatically across \textbf{five of six} unseen models: on \texttt{Qwen2.5-1.5B} ($9.842$ PPL, $93\text{ s}$) and \texttt{Qwen2.5-3B} ($8.395$ PPL, $138\text{ s}$), the frozen $0.5\text{B}$ codec outperforms \texttt{MXFP4}, \texttt{GroupRTN}, \texttt{Hadamard}, and even natively trained \texttt{3D-AE}; on \texttt{TinyLlama-1.1B} ($9.210$ PPL, $38\text{ s}$) and \texttt{Mistral-7B-v0.1} ($5.217$ PPL), it achieves $19.91$--$19.99\text{ dB}$ SNR; and on \texttt{Phi-3.5-mini}, \texttt{Transfer-3D-AE} ($7.130$ PPL) improves over natively trained \texttt{3D-AE} by $-2.20\text{ PPL}$ because the mild source compander ($c{\approx}0.14$) avoids overfitting to fused-projection outlier tiles. Equally informative is the \textbf{unit-gain failure boundary}: transfer collapses on \texttt{SmolLM2-1.7B} ($352.7$/$4.75{\times}10^5$ PPL) and \texttt{Transfer-3D-Fold} on \texttt{Phi-3.5-mini} ($155.9$ PPL)---precisely the two models whose native learned layer gains $\exp(\alpha_{g,d})$ average $2.41\times$--$3.11\times$ higher than \texttt{Qwen2.5-0.5B} ($1.11\times$) alongside extreme outlier kurtosis ($218.7$ on \texttt{SmolLM2} \texttt{o\_proj}, $64.5$ on \texttt{Phi-3.5} \texttt{qkv\_proj}). Thus, zero-shot transfer provides near-instant data-free compression whenever target weight RMS stays within ${\sim}2\times$ of the source distribution, while per-layer gain calibration remains essential under large scale shifts.

\begin{table}[t]
\caption{Zero-shot cross-model transfer of the frozen \texttt{Qwen2.5-0.5B} codec ($0$ training epochs, unit gain $s_{g,d}{=}1.0$) to six unseen LLMs ($1.1\text{B}$--$7.24\text{B}$) compared against natively trained codecs and \texttt{MXFP4}.}
\label{tab:transfer}
\centering
\scriptsize
\setlength{\tabcolsep}{4pt}
\resizebox{\linewidth}{!}{%
\begin{tabular}{lccccccc}
\toprule
Unseen Target Model & MXFP4 Wiki2 & Native 3D-AE / Fold4 Wiki2 & Transfer-3D-AE SNR / Wiki2 / C4 & Time & Transfer-Fold4 SNR / Wiki2 / C4 & Time \\
\midrule
TinyLlama-1.1B & 8.965 & 9.058 / 9.744 & 19.91 dB / 9.210 / 11.362 & 37.7 s & 19.97 dB / 9.223 / 11.535 & 68.9 s \\
Qwen2.5-1.5B & 10.008 & 9.956 / 9.829 & 19.88 dB / \textbf{9.887} / 16.260 & 65.7 s & 19.92 dB / \textbf{9.842} / \textbf{16.043} & 93.1 s \\
SmolLM2-1.7B & 11.324 & 10.256 / 12.320 & 19.95 dB / 352.7$^\dagger$ / 570.3$^\dagger$ & 81.2 s & 19.46 dB / $4.75{\times}10^5$$^\dagger$ / $3.76{\times}10^5$$^\dagger$ & 156.4 s \\
Qwen2.5-3B & 8.476 & 9.064 / 8.387 & 19.84 dB / \textbf{8.395} / 14.207 & 137.8 s & 19.94 dB / \textbf{8.449} / \textbf{14.155} & 234.6 s \\
Phi-3.5-mini & 6.584 & 9.330 / 6.714 & 20.14 dB / \textbf{7.130} / 11.644 & 203.5 s & 20.15 dB / 155.9$^\dagger$ / 799.7$^\dagger$ & 291.2 s \\
Mistral-7B-v0.1 & 5.266 & 5.212 / 5.202 & 19.95 dB / \textbf{5.243} / 8.940 & 594.5 s & 19.99 dB / \textbf{5.217} / \textbf{8.893} & 692.0 s \\
\bottomrule
\multicolumn{7}{l}{\scriptsize $^\dagger$Unit-gain ($s_{g,d}{=}1.0$) collapse on models with $2.4\times$--$3.1\times$ target RMS shift and extreme outlier kurtosis (Section~\ref{sec:structure}).}
\end{tabular}%
}
\end{table}

\subsection{Zero-Shot Downstream Reasoning and Perplexity Impact Study}
\label{sec:zeroshot_ppl}
\begin{figure}[t]
\centering
\includegraphics[width=\linewidth]{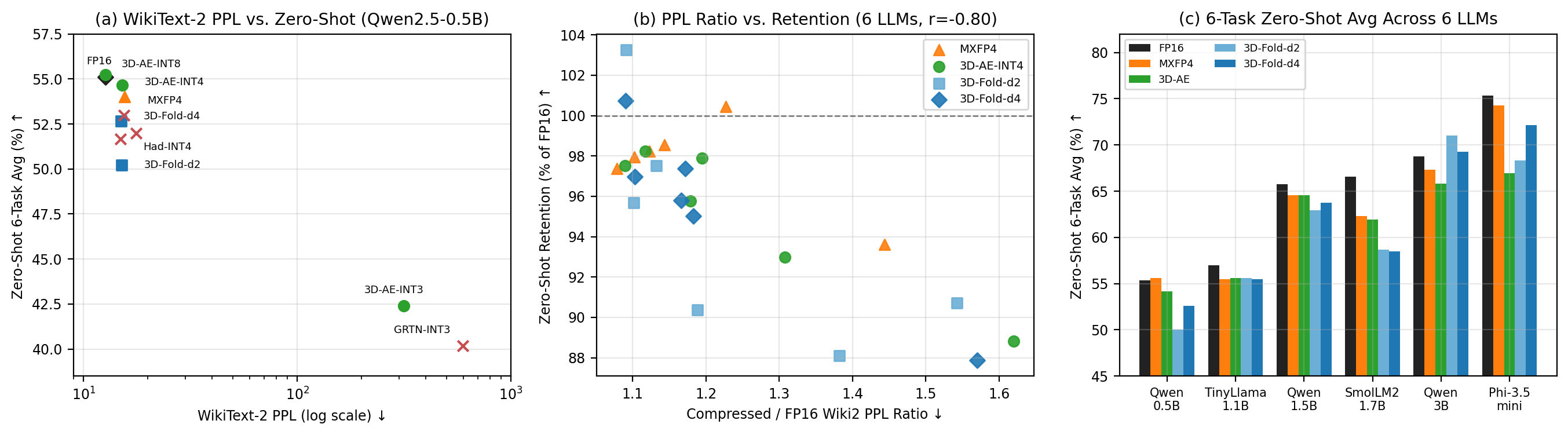}
\caption{Zero-shot accuracy and perplexity impact: (a) \texttt{Qwen2.5-0.5B} $11$-point sweep ($N{=}300$/task, $r{=}-0.9629$, $p{=}2.02{\times}10^{-6}$); (b) relative \texttt{Wiki2 PPL} inflation vs.\ \texttt{FP16} accuracy retention across $24$ compressed $4$-bit runs ($r{=}-0.8028$, $p{=}2.35{\times}10^{-6}$); (c) six-task zero-shot averages across six LLMs ($N{=}200$/task).}
\label{fig:zeroshot_ppl}
\end{figure}

To quantify how weight compression and perplexity inflation impact downstream reasoning, we evaluate six standard zero-shot benchmarks via \texttt{lm-eval}-style \texttt{FP16} log-likelihood scoring: byte-normalized \texttt{acc\_norm} on \texttt{ARC-Easy}, \texttt{ARC-Challenge}, \texttt{PIQA}, and \texttt{HellaSwag}, and unnormalized \texttt{acc} on \texttt{WinoGrande} and \texttt{BoolQ}, alongside task-native gold-continuation perplexity (\textbf{Gold PPL}, $\exp(\overline{\mathrm{NLL}}_{\mathrm{gold}})$). We report macro-averaged binomial standard errors ($\pm\text{SE} = \frac{1}{6}\sqrt{\sum_{i=1}^6 p_i(1-p_i)/N}$, yielding ${\approx}\pm 1.14\%$ at $N{=}300$/task and ${\approx}\pm 1.35\%$ at $N{=}200$/task) and exact two-sided Pearson/Spearman $p$-values across (1) an $11$-variant bitwidth sweep on \texttt{Qwen2.5-0.5B} ($N{=}300$/task, Table~\ref{tab:ppl_impact_sweep}) and (2) all six $0.5\text{B}$--$3.8\text{B}$ LLMs across \texttt{FP16}, \texttt{MXFP4}, \texttt{GroupRTN-INT4}, \texttt{Hadamard-INT4}, \texttt{3D-AE}, and \texttt{3D-Fold} ($N{=}200$/task, Table~\ref{tab:zeroshot_six_models} and Fig.~\ref{fig:zeroshot_ppl}).

\begin{enumerate}
    \item \textbf{Cross-bitwidth cliff ($r{=}-0.9629$, $p{=}2.02{\times}10^{-6}$):} Across all $11$ regimes on \texttt{Qwen2.5-0.5B}, $\log(\text{Wiki2 PPL})$ strongly tracks accuracy collapse ($r{=}-0.9629, p{=}2.02{\times}10^{-6}$; $\log(\text{Gold PPL})$ $r{=}-0.9630, p{=}2.00{\times}10^{-6}$, $\rho{=}-0.9273, p{=}3.97{\times}10^{-5}$). \texttt{3D-AE-INT8-g64} matches \texttt{FP16} ($55.22{\pm}1.13\%$ vs.\ $55.11{\pm}1.14\%$), while \texttt{3D-AE-INT4-g64} retains $99.2\%$ of \texttt{FP16} ($54.67{\pm}1.14\%$), ahead of \texttt{MXFP4} ($54.00\%$), \texttt{GroupRTN-INT4-g64} ($53.00\%$), and \texttt{Hadamard-INT4} ($51.67\%$). At $3$ bits, accuracy falls to $42.39\%$ (\texttt{3D-AE-INT3}) vs.\ $40.17\%$ (\texttt{GroupRTN-INT3}, $+2.22\%$).
    \item \textbf{Gold PPL resolves narrow $4$-bit differences ($p{=}0.0025$):} Inside the narrow $4$-bit band ($14.87$--$17.65$ Wiki2 PPL, $N{=}7$), static \texttt{WikiText-2} perplexity does not separate variants ($r{=}-0.0372, p{=}0.937$): e.g., \texttt{Hadamard-INT4} attains lowest $4$-bit Wiki2 PPL ($14.872$) yet drops on \texttt{BoolQ} ($65.0\% \to 44.7\%$). Task-native \textbf{Gold PPL} remains statistically significant even inside this tight $4$-bit band ($r{=}-0.8282, p{=}0.0214$; $\rho{=}-0.9286, p{=}0.0025$).
    \item \textbf{Six-model retention and \texttt{3D-Fold} recovery ($r{=}-0.8468$, $p{=}1.82{\times}10^{-7}$):} Across all $24$ compressed $4$-bit runs spanning six LLMs, relative perplexity inflation $\log(\text{Wiki2}/\text{FP16})$ strongly predicts accuracy drop ($r{=}-0.8468, p{=}1.82{\times}10^{-7}$ on $\Delta\text{ZS-Avg}$; $r{=}-0.8028, p{=}2.35{\times}10^{-6}$ on Retention \%). Fixing cross-layer PPL spikes via \texttt{3D-Fold} directly restores downstream accuracy: on \texttt{Qwen2.5-3B}, \texttt{3D-Fold-d2}/\texttt{d4} reach $\mathbf{71.00\%}$/$69.25\%$ (surpassing \texttt{MXFP4} $67.33\%$, \texttt{GroupRTN} $65.67\%$, and \texttt{Hadamard} $67.42\%$); on \texttt{Phi-3.5-mini}, \texttt{3D-Fold-d4} recovers $\mathbf{+5.25\%}$ over \texttt{3D-AE} ($66.92\% \to 72.17\%$). Overall, best-per-model 3D compression retains \textbf{$97.62\%$} of \texttt{FP16} accuracy ($63.24\%$ mean vs.\ $64.79\%$ \texttt{FP16}, $63.26\%$ \texttt{MXFP4}, $63.21\%$ \texttt{GroupRTN}, and $62.66\%$ \texttt{Hadamard}).
\end{enumerate}

\begin{table}[t]
\caption{Perplexity vs.\ zero-shot reasoning sweep on \texttt{Qwen/Qwen2.5-0.5B} ($N{=}300$/task, $1{,}800$ queries/method; macro binomial $\text{SE} \approx \pm 1.14\%$).}
\label{tab:ppl_impact_sweep}
\centering
\scriptsize
\resizebox{\linewidth}{!}{%
\begin{tabular}{lcccccccccc}
\toprule
Method & BPW & Wiki2 PPL & Gold PPL & Avg $\pm$ SE (\%) & Ret (\%) & ARC-E & ARC-C & PIQA & WinoG & BoolQ / HellaS \\
\midrule
FP16-Reference & 16.00 & 12.673 & 17.90 & $55.11 \pm 1.14$ & 100.0 & 57.0 & 32.3 & 71.7 & 54.7 & 65.0 / 50.0 \\
3D-AE-INT8-g64 & 8.25 & 12.685 & 18.32 & $55.22 \pm 1.13$ & 100.2 & 56.7 & 32.0 & 71.7 & 55.7 & 65.0 / 50.3 \\
Hadamard-INT4-g64 & 4.25 & 14.872 & 20.52 & $51.67 \pm 1.14$ & 93.7 & 58.3 & 33.0 & 70.3 & 57.3 & 44.7 / 46.3 \\
3D-Fold-d4-auto-INT4-g64 & 4.25 & 14.994 & 19.03 & $52.67 \pm 1.14$ & 95.6 & 55.3 & 29.3 & 66.7 & 55.3 & 62.0 / 47.3 \\
3D-Fold-d2-auto-INT4-g64 & 4.25 & 15.061 & 21.51 & $50.22 \pm 1.14$ & 91.1 & 55.0 & 31.7 & 71.3 & 55.3 & 41.0 / 47.0 \\
\textbf{3D-AE-INT4-g64} & \textbf{4.25} & 15.137 & \textbf{18.93} & $\mathbf{54.67 \pm 1.14}$ & \textbf{99.2} & \textbf{66.0} & 32.3 & 69.7 & 58.3 & 52.3 / 49.3 \\
GroupRTN-INT4-g64 & 4.25 & 15.435 & 19.59 & $53.00 \pm 1.14$ & 96.2 & 61.0 & 28.3 & 69.3 & 58.7 & 48.3 / 52.3 \\
MXFP4-E2M1-g32 & 4.25 & 15.547 & 17.00 & $54.00 \pm 1.14$ & 98.0 & 64.3 & 29.3 & 67.3 & 55.3 & 59.7 / 48.0 \\
GroupRTN-INT4-g128 & 4.12 & 17.648 & 20.23 & $52.00 \pm 1.14$ & 94.4 & 58.3 & 27.3 & 69.3 & 59.7 & 47.3 / 50.0 \\
\textbf{3D-AE-INT3-g64} & 3.25 & 314.485 & 436.33 & $\mathbf{42.39 \pm 1.13}$ & \textbf{76.9} & 38.3 & 23.7 & 59.0 & 54.7 & 41.3 / 37.3 \\
GroupRTN-INT3-g128 & 3.12 & 597.352 & 555.20 & $40.17 \pm 1.13$ & 72.9 & 32.3 & 26.0 & 55.3 & 47.0 & 44.0 / 36.3 \\
\bottomrule
\end{tabular}%
}
\end{table}

\begin{table}[t]
\caption{Six-model zero-shot benchmark evaluation ($N{=}200$/task, $1{,}200$ queries/variant; macro binomial $\text{SE}\approx\pm 1.35\%$) comparing \texttt{FP16}, \texttt{MXFP4}, \texttt{GroupRTN-INT4}, \texttt{Hadamard-INT4}, \texttt{3D-AE-INT4}, and \texttt{3D-Fold} ($d{\in}\{2,4\}$).}
\label{tab:zeroshot_six_models}
\centering
\scriptsize
\setlength{\tabcolsep}{3pt}
\resizebox{\linewidth}{!}{%
\begin{tabular}{llccccccccccc}
\toprule
Model & Method & BPW & Wiki2 PPL & Gold PPL & Avg (\%) & Ret (\%) & ARC-E & ARC-C & PIQA & WinoG & BoolQ & HellaS \\
\midrule
Qwen2.5-0.5B & FP16-Reference & 16.00 & 12.673 & 17.77 & 55.33 & 100.0 & 55.5 & 32.0 & 70.5 & 57.0 & 64.0 & 53.0 \\
 & MXFP4-E2M1-g32 & 4.25 & 15.547 & 16.76 & \textbf{55.58} & \textbf{100.5} & 65.5 & 29.5 & 68.0 & 57.5 & 62.5 & 50.5 \\
 & GroupRTN-INT4-g64$^*$ / Hadamard$^*$ & 4.25 & 15.435 / 14.872 & 19.59 / 20.52 & 53.00 / 51.67 & 96.2 / 93.7 & 61.0/58.3 & 28.3/33.0 & 69.3/70.3 & 58.7/57.3 & 48.3/44.7 & 52.3/46.3 \\
 & 3D-AE-INT4-g64 & 4.25 & 15.137 & 18.88 & 54.17 & 97.9 & 64.5 & 31.5 & 69.5 & 60.5 & 50.5 & 48.5 \\
 & 3D-Fold-d2 / d4 (INT4-g64) & 4.25 & 15.061 / \textbf{14.994} & 21.45 / 18.99 & 50.00 / 52.58 & 90.4 / 95.0 & 55.0/53.0 & 29.5/29.5 & 69.5/65.5 & 59.5/56.0 & 40.0/63.5 & 46.5/48.0 \\
\midrule
TinyLlama-1.1B & FP16-Reference & 16.00 & 8.315 & 19.29 & 57.00 & 100.0 & 55.0 & 32.5 & 74.5 & 59.0 & 62.5 & 58.5 \\
 & MXFP4 / GroupRTN / Hadamard & 4.25 & 8.965 / \textbf{8.828} / 9.110 & 23.26 / 25.65 / 20.97 & 55.50 / \textbf{56.42} / 55.00 & 97.4 / \textbf{99.0} / 96.5 & 53.5/56.0/53.0 & 33.0/31.0/33.5 & 72.0/72.0/74.0 & 59.0/62.5/57.0 & 61.0/60.5/57.0 & 54.5/56.5/55.5 \\
 & \textbf{3D-AE} / \textbf{Fold-d2} / Fold-d4 & 4.25 & 9.058 / 9.412 / 9.744 & 22.69 / 23.48 / \textbf{18.75} & 55.58 / 55.58 / 55.50 & 97.5 / 97.5 / 97.4 & 52.0/52.0/54.0 & 32.0/30.0/35.0 & 72.0/73.5/75.0 & 60.5/61.0/55.5 & 59.5/62.0/57.0 & 57.5/55.0/56.5 \\
\midrule
Qwen2.5-1.5B & FP16-Reference & 16.00 & 8.912 & 14.54 & 65.75 & 100.0 & 71.5 & 43.0 & 77.5 & 65.0 & 74.5 & 63.0 \\
 & MXFP4 / GroupRTN / Hadamard & 4.25 & 10.008 / 10.126 / 9.950 & 14.50 / 16.49 / 16.08 & 64.58 / 63.58 / \textbf{65.75} & 98.2 / 96.7 / \textbf{100.0} & 71.0/70.5/70.5 & 38.5/40.0/44.5 & 76.0/76.0/77.5 & 65.5/64.5/64.5 & 73.5/69.0/75.5 & 63.0/61.5/62.0 \\
 & \textbf{3D-AE} / Fold-d2 / Fold-d4 & 4.25 & 9.956 / \textbf{9.813} / 9.829 & \textbf{11.80} / 15.15 / 16.10 & 64.58 / 62.92 / 63.75 & 98.2 / 95.7 / 97.0 & 72.0/67.5/67.0 & 42.0/40.0/41.5 & 76.0/76.5/74.5 & 62.0/62.5/63.5 & 74.0/71.0/75.0 & 61.5/60.0/61.0 \\
\midrule
SmolLM2-1.7B & FP16-Reference & 16.00 & 7.845 & 14.37 & 66.58 & 100.0 & 73.5 & 43.5 & 77.5 & 66.5 & 75.5 & 63.0 \\
 & MXFP4 / GroupRTN / Hadamard & 4.25 & 11.324 / \textbf{9.265} / 9.906 & 20.35 / 14.52 / 15.21 & 62.33 / \textbf{64.83} / 63.17 & 93.6 / \textbf{97.4} / 94.9 & 67.5/72.0/71.0 & 39.0/43.0/39.5 & 73.0/76.5/74.5 & 62.5/63.0/61.5 & 73.5/74.0/73.0 & 58.5/60.5/59.5 \\
 & 3D-AE / Fold-d2 / Fold-d4 & 4.25 & 10.256 / 10.840 / 12.320 & 18.35 / 24.12 / 21.15 & 61.92 / 58.67 / 58.50 & 93.0 / 88.1 / 87.9 & 69.0/63.0/66.0 & 39.5/35.5/36.0 & 69.5/70.5/69.5 & 60.5/57.0/60.5 & 75.0/67.5/65.0 & 58.0/58.5/54.0 \\
\midrule
Qwen2.5-3B & FP16-Reference & 16.00 & 7.692 & 12.74 & 68.75 & 100.0 & 75.5 & 45.0 & 82.5 & 69.0 & 77.0 & 63.5 \\
 & MXFP4 / GroupRTN / Hadamard & 4.25 & 8.476 / 9.434 / 9.568 & 12.09 / 14.71 / 15.19 & 67.33 / 65.67 / 67.42 & 97.9 / 95.5 / 98.1 & 71.5/72.0/72.5 & 42.5/42.0/44.0 & 83.0/80.0/82.0 & 68.5/67.5/68.0 & 73.5/70.5/75.0 & 65.0/62.0/63.0 \\
 & 3D-AE / \textbf{Fold-d2} / \textbf{Fold-d4} & 4.25 & 9.064 / 8.394 / \textbf{8.387} & 16.49 / \textbf{11.22} / 14.78 & 65.83 / \textbf{71.00} / 69.25 & 95.8 / \textbf{103.3} / 100.7 & 67.5/78.5/73.0 & 42.5/50.0/46.5 & 81.0/82.0/81.5 & 68.0/73.5/76.0 & 73.0/78.0/74.5 & 63.0/64.0/64.0 \\
\midrule
Phi-3.5-mini & FP16-Reference & 16.00 & 5.758 & 13.20 & 75.33 & 100.0 & 83.0 & 60.0 & 75.5 & 78.5 & 88.5 & 66.5 \\
 & MXFP4 / GroupRTN / Hadamard & 4.25 & 6.584 / \textbf{6.542} / 6.846 & 20.33 / 10.79 / 11.21 & \textbf{74.25} / 73.75 / 72.92 & \textbf{98.6} / 97.9 / 96.8 & 80.0/81.5/81.5 & 59.0/57.0/55.5 & 77.0/74.5/73.5 & 76.0/76.0/76.0 & 86.5/88.0/86.5 & 67.0/65.5/64.5 \\
 & 3D-AE / Fold-d2 / \textbf{Fold-d4} & 4.25 & 9.330 / 8.882 / 6.714 & 28.80 / 12.53 / 17.77 & 66.92 / 68.33 / 72.17 & 88.8 / 90.7 / 95.8 & 76.0/76.0/79.0 & 48.0/49.0/54.0 & 74.0/75.0/75.5 & 61.5/70.0/74.5 & 82.5/81.0/87.0 & 59.5/59.0/63.0 \\
\bottomrule
\multicolumn{13}{l}{\scriptsize $^*$\texttt{Qwen2.5-0.5B} \texttt{GroupRTN}/\texttt{Hadamard} values from $N{=}300$/task sweep (Table~\ref{tab:ppl_impact_sweep}).}
\end{tabular}%
}
\end{table}

\section{Mechanistic Analysis, Weight-Matrix Regimes, and Failure Diagnosis}
\label{sec:mechanism}

\subsection{Emergent Hadamard Micro-Incoherence and Super-Linear Companding}
\begin{figure}[t]
\centering
\includegraphics[width=\linewidth]{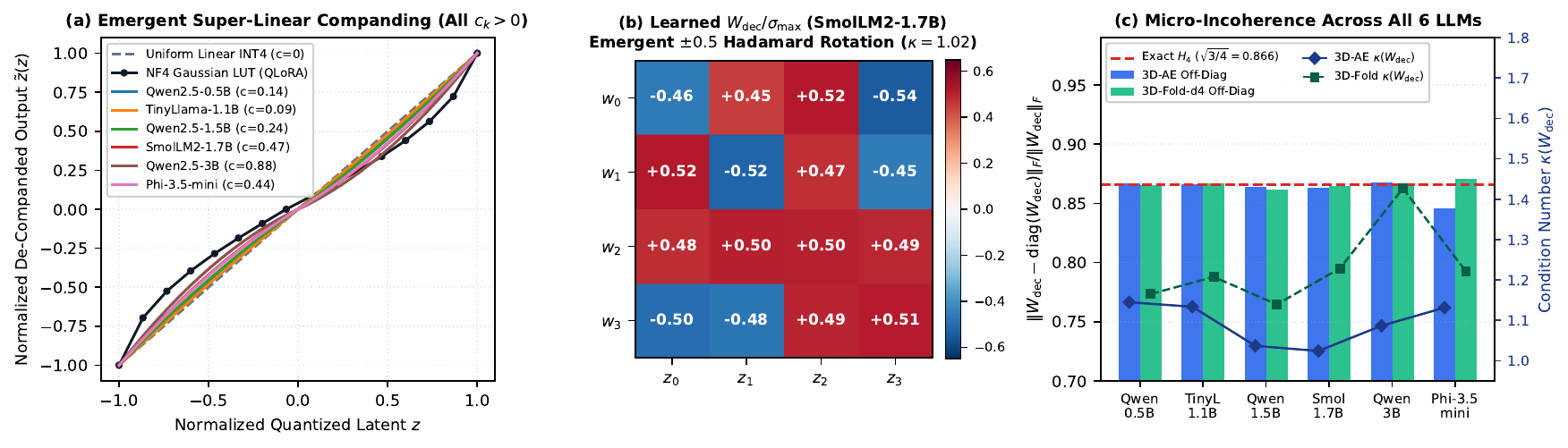}
\caption{Mechanistic analysis across trained checkpoints: (a) learned odd quadratic de-companding ($c_k > 0$ on $100\%$ of channels) approximating \texttt{NF4} non-uniform tail expansion in 1 FMA; (b) learned $W_{\mathrm{dec}}/\sigma_{\max}$ on \texttt{SmolLM2-1.7B} spontaneously forming a $\pm 0.5$ $4{\times}4$ Walsh--Hadamard rotation ($\kappa{=}1.02$); (c) off-diagonal Frobenius ratio hugging exact $H_4$ ($\sqrt{3/4}{=}0.866$) and condition number $\kappa(W_{\mathrm{dec}})$ across all six $0.5\text{B}$--$3.8\text{B}$ LLMs (\texttt{Mistral-7B} matches at $0.8664$, $\kappa{=}1.021$).}
\label{fig:mechanism}
\end{figure}

Why does a $24$-parameter online decoder trained from unconstrained random initialization outperform both uniform \texttt{GroupRTN} and \texttt{MXFP4} by $+0.9$--$1.8\text{ dB}$ SNR without any hardcoded Hadamard transform or LUT? Inspecting the converged decoder parameters across all seven LLMs (Fig.~\ref{fig:mechanism}) uncovers two spontaneously emergent information-theoretic primitives:
\begin{enumerate}
    \item \textbf{Emergent $4{\times}4$ Walsh--Hadamard Micro-Rotation:} Although $W_{\mathrm{dec}} \in \mathbb{R}^{4\times 4}$ is initialized from unstructured Kaiming-uniform noise with zero orthogonality regularization, SGD converges on every single LLM to a nearly orthogonal equal-magnitude matrix whose entries sit near $\pm 0.5\sigma_{\max}$ (Fig.~\ref{fig:mechanism}b). Across all seven models (including \texttt{Mistral-7B-v0.1}, where \texttt{3D-Fold-d4} \texttt{row\_ae} reaches off-diagonal ratio $0.8664$ and $\kappa{=}1.021$), the off-diagonal Frobenius energy ratio $\|W_{\mathrm{dec}}-\mathrm{diag}(W_{\mathrm{dec}})\|_F/\|W_{\mathrm{dec}}\|_F$ lies in $[0.846, 0.878]$, hugging the exact theoretical value $\sqrt{3/4} = 0.8660$ of a $4{\times}4$ Walsh--Hadamard matrix $H_4/2$, with tight condition numbers $\kappa(W_{\mathrm{dec}}) \in [1.02, 1.27]$ (Fig.~\ref{fig:mechanism}c). Thus, the codec spontaneously learns \emph{micro-scale incoherence processing} that spreads local outliers across all four quantized latents at $4.0\text{ MACs/weight}$, avoiding $O(n\log n)$ online activation rotations.
    \item \textbf{Emergent NF4-Like Super-Linear De-Companding:} Across $100\%$ of learned decoder channels on all seven models ($44/44$ coefficients across \texttt{3D-AE} and \texttt{Mistral-7B} \texttt{3D-Fold}), $c_k > 0$ strictly ($c_k \in [0.078, 1.288]$). Positive $c_k$ makes $\tilde{z}_k = \hat{z}_k + c_k\hat{z}_k|\hat{z}_k|$ super-linearly expanding (Fig.~\ref{fig:mechanism}a): the offline MLP encoder compresses heavy-tailed weights inward toward uniform \texttt{INT4} bins, and the online decoder stretches tail bins outward quadratically---approximating non-uniform Gaussian Lloyd--Max / \texttt{NF4} quantiles~\citep{dettmers2023qlora} in a single FMA with zero LUTs.
\end{enumerate}

\subsection{Weight-Matrix Properties Governing \texttt{3D-AE} vs.\ \texttt{3D-Fold} and Joint Failure Regimes}
\label{sec:structure}
\begin{figure}[t]
\centering
\includegraphics[width=\linewidth]{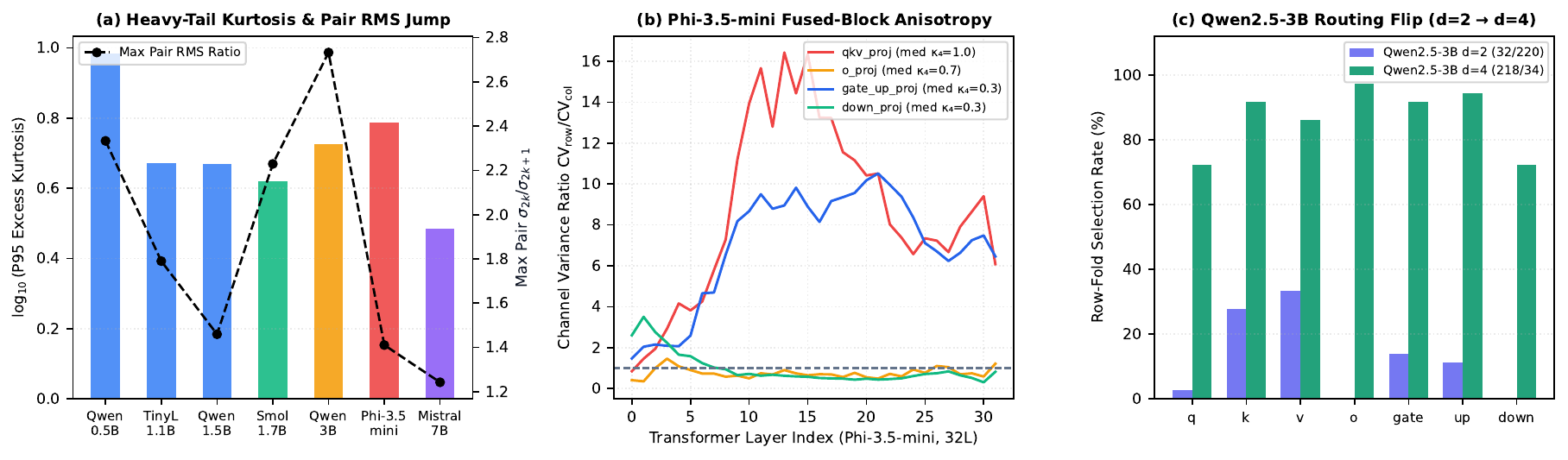}
\caption{Weight-matrix structural and failure analysis: (a) P95 excess kurtosis and max cross-layer pair RMS jump across all seven LLMs (identifying \texttt{Qwen2.5-3B}'s $2.73\times$ jump); (b) \texttt{Phi-3.5-mini} fused-projection channel-variance anisotropy $\mathrm{CV}_{\mathrm{row}}/\mathrm{CV}_{\mathrm{col}}$ peaking at $16.5\times$ in \texttt{qkv\_proj} and $10.5\times$ in \texttt{gate\_up\_proj}; (c) \texttt{Qwen2.5-3B} per-projection row-fold selection rate flipping from $32/220$ ($d{=}2$) to $218/34$ ($d{=}4$).}
\label{fig:weight_structure}
\end{figure}

To determine quantitatively when cross-layer fusion (\texttt{3D-AE}) beats intra-layer self-folding (\texttt{3D-Fold}) and when both fail, Table~\ref{tab:weight_structure} and Fig.~\ref{fig:weight_structure} measure four structural statistics across all $1{,}290$ quantized matrices spanning all seven LLMs: excess kurtosis $\kappa_4 = \mathbb{E}[(w-\mu)^4]/\sigma^4 - 3$, row/column channel RMS coefficients of variation ($\mathrm{CV}_{\mathrm{row}}, \mathrm{CV}_{\mathrm{col}}$), consecutive-layer RMS jump ratio $\max(\sigma_{2k}/\sigma_{2k+1}, \sigma_{2k+1}/\sigma_{2k})$, and cross-layer channel-profile correlations.

\begin{table}[t]
\caption{Weight-matrix structural statistics across all seven LLMs ($1{,}290$ total quantized linear layers): excess kurtosis ($\kappa_4$), row/column channel-RMS variation ($\mathrm{CV}$), consecutive-layer pair RMS jump ($\sigma_{2k}/\sigma_{2k+1}$), and cross-layer profile correlations.}
\label{tab:weight_structure}
\centering
\scriptsize
\setlength{\tabcolsep}{3.5pt}
\resizebox{\linewidth}{!}{%
\begin{tabular}{lcccccccccc}
\toprule
Model & Layers & Med $\kappa_4$ & P95 $\kappa_4$ & Max $\kappa_4$ & $\mathrm{CV}_{\mathrm{row}}$ & $\mathrm{CV}_{\mathrm{col}}$ & Mean Pair RMS & Max Pair RMS & Row/Col Corr & Best 3D Codec \\
\midrule
Qwen2.5-0.5B & 168 & 2.13 & 9.7 & 39.6 & 0.233 & 0.149 & 1.084 & 2.33 & 0.240 / 0.410 & \texttt{3D-Fold-d4} (14.99) \\
TinyLlama-1.1B & 154 & 1.01 & 4.7 & 297.2 & 0.169 & 0.101 & 1.071 & 1.79 & 0.287 / 0.522 & \texttt{3D-AE} (9.06) \\
Qwen2.5-1.5B & 196 & 1.35 & 4.7 & 155.7 & 0.199 & 0.127 & 1.051 & 1.46 & 0.283 / 0.498 & \texttt{3D-Fold-d2} (9.81) \\
SmolLM2-1.7B & 168 & 0.87 & 4.2 & 218.7 & 0.151 & 0.066 & 1.061 & 2.23 & 0.346 / 0.534 & \texttt{3D-AE} (10.26) \\
Qwen2.5-3B & 252 & 1.15 & 5.3 & 46.1 & 0.219 & 0.135 & \textbf{1.100} & \textbf{2.73} & 0.266 / 0.479 & \texttt{3D-Fold-d4} (8.39) \\
Phi-3.5-mini & 128 & 0.55 & 6.1 & 64.5 & 0.121 & 0.060 & 1.028 & 1.41 & 0.615 / 0.437 & \texttt{3D-Fold-d4} (6.71) \\
Mistral-7B-v0.1 & 224 & 0.77 & 3.0 & 66.8 & 0.146 & 0.085 & 1.026 & 1.24 & 0.308 / 0.586 & \texttt{3D-Fold-d4} (5.20) \\
\bottomrule
\end{tabular}%
}
\end{table}

Three actionable regime boundaries emerge directly from Table~\ref{tab:weight_structure}:
\begin{itemize}
    \item \textbf{When \texttt{3D-AE} outperforms or matches \texttt{3D-Fold}:} Models with separate projections, high cross-layer column-profile correlation (${>}0.50$), and modest inter-layer RMS jumps ($\le 2.2\times$)---such as \texttt{TinyLlama-1.1B} ($\text{col corr }0.522$, $\text{max pair RMS }1.79$) and \texttt{SmolLM2-1.7B} ($\text{col corr }0.534$)---benefit from cross-layer pairing without needing $2\times$ branch training.
    \item \textbf{When \texttt{3D-Fold} decisively outperforms \texttt{3D-AE}:} Whenever either (i) consecutive layers exhibit severe RMS magnitude jumps---\texttt{Qwen2.5-3B} has the largest cross-layer jump of all seven models ($\text{mean }1.100$, $\text{max }2.73\times$), forcing \texttt{3D-AE} to degrade to $9.064$ PPL before \texttt{3D-Fold-d4} restores $8.387$---or (ii) fused projections concatenate sub-matrices with sharply different channel variances (\texttt{Phi-3.5-mini}, below).
    \item \textbf{When both fail:} At uniform $2$-bit precision (\texttt{INT2}, $2.25\text{ BPW}$, $8.31$--$8.69\text{ dB}$ SNR), extreme heavy-tailed layers ($\max \kappa_4 \in [39.6, 297.2]$, e.g., $297.2$ in \texttt{TinyLlama-1.1B} and $218.7$ in \texttt{SmolLM2-1.7B} \texttt{o\_proj}) saturate a $4$-level symmetric grid; recovering sub-$3$-bit fidelity requires Hessian-weighted rounding (\texttt{GPTQ}/\texttt{QuIP\#}) or quantization-aware fine-tuning. Similarly, unit-gain zero-shot transfer fails when target layer RMS shifts by ${>}2\times$ under extreme kurtosis (Section~\ref{sec:transfer}).
\end{itemize}

\subsection{Failure and Routing-Flip Analysis: \texttt{Phi-3.5-mini} and \texttt{Qwen2.5-3B}}
Table~\ref{tab:flip_diag} breaks down per-projection kurtosis, channel-variance anisotropy, inter-slice RMS ratios, and $d{=}2 \to d{=}4$ routing decisions for \texttt{Phi-3.5-mini-instruct} and \texttt{Qwen2.5-3B}, explaining two seemingly distinct routing phenomena:

\paragraph{1. \texttt{Phi-3.5-mini-instruct} (\texttt{3D-AE} collapse $9.330 \to 6.714$ PPL; routing shift $89/39 \to 67/61$).}
In \texttt{Phi-3.5-mini}, \texttt{qkv\_proj} ($9216{\times}3072$) and \texttt{gate\_up\_proj} ($16384{\times}3072$) fuse heterogeneous sub-projections along the row dimension. Across middle layers ($L_{10}$--$L_{22}$), their channel-variance ratio $\mathrm{CV}_{\mathrm{row}}/\mathrm{CV}_{\mathrm{col}}$ surges to $10.5\times$--$16.5\times$ (Fig.~\ref{fig:weight_structure}b), with \texttt{qkv\_proj} reaching $\max\kappa_4 = 64.5$ and inter-slice row RMS ratio jumping from $1.19$ ($d{=}2$) to $1.35$ ($d{=}4$). Consequently, \texttt{3D-Fold} locks $94$--$97\%$ of \texttt{qkv\_proj} ($31/1$ at $d{=}2$, $30/2$ at $d{=}4$) and $84$--$88\%$ of \texttt{gate\_up\_proj} ($28/4$, $27/5$) to \textbf{row-folding}, while locking $91$--$94\%$ of column-anisotropic \texttt{down\_proj} ($3/29$, $2/30$) to \textbf{column-folding}. Critically, \textbf{$19$ of the $22$ layers that flip between $d{=}2$ ($89/39$) and $d{=}4$ ($67/61$) occur in \texttt{o\_proj}} ($27/5 \to 8/24$), where \texttt{o\_proj} exhibits high kurtosis ($\max\kappa_4{=}24.8$) and column anisotropy ($\mathrm{CV}_{\mathrm{col}}{=}0.107 > \mathrm{CV}_{\mathrm{row}}{=}0.074$): increasing depth from $d{=}2 \to d{=}4$ increases column-slice RMS contrast ($1.03 \to 1.07$), enabling $4$-way column folding to isolate head-output outlier columns and drive the $-2.17$ PPL ($+3.84\%$ zero-shot) jump from \texttt{3D-Fold-d2} ($8.882$) to \texttt{3D-Fold-d4} ($6.714$).

\paragraph{2. \texttt{Qwen2.5-3B} (global routing flip $32/220$ at $d{=}2 \to 218/34$ at $d{=}4$).}
Unlike \texttt{Phi-3.5-mini}'s projection-specific shift, \texttt{Qwen2.5-3B} flips globally across all seven projection families from $87\%$ column-fold ($32/220$) at $d{=}2$ to $87\%$ row-fold ($218/34$) at $d{=}4$ (Fig.~\ref{fig:weight_structure}c), while maintaining nearly identical accuracy ($8.394$ vs.\ $8.387$ PPL; $20.22$ vs.\ $20.19\text{ dB}$ SNR). Table~\ref{tab:flip_diag} reveals two coupled causes: first, on large MLP matrices (\texttt{gate\_proj}, \texttt{up\_proj}, \texttt{down\_proj}), inter-slice RMS ratios are nearly isotropic along both axes ($1.00$--$1.01$), making the per-layer MSE gap between \texttt{row\_ae} and \texttt{col\_ae} narrow (${<}0.05\text{ dB}$) so whichever independently trained branch converges to a slightly better conditioning/companding optimum wins the majority of isotropic tiebreaks; second, on row-anisotropic attention projections (\texttt{q\_proj}: $\mathrm{CV}_{\mathrm{row}}/\mathrm{CV}_{\mathrm{col}}{=}2.82\times$; \texttt{k\_proj}: $2.27\times$), increasing depth from $d{=}2 \to d{=}4$ widens row-slice contrast (\texttt{q\_proj} $1.08 \to 1.17$, \texttt{k\_proj} $1.16 \to 1.18$) while column contrast remains flat ($1.00$--$1.01$), tipping the \texttt{row\_ae} branch ahead of \texttt{col\_ae} and flipping $186$ layers to row-folding. This confirms why the $1$-bit dual-branch router is essential: it simultaneously adapts to hard structural anisotropy (\texttt{Phi-3.5-mini}) and hedges against branch-level optimization variance (\texttt{Qwen2.5-3B}) at zero inference MAC overhead.

\begin{table}[t]
\caption{Per-projection structural breakdown diagnosing routing shifts in \texttt{Phi-3.5-mini-instruct} ($89/39 \to 67/61$) and \texttt{Qwen2.5-3B} ($32/220 \to 218/34$).}
\label{tab:flip_diag}
\centering
\scriptsize
\setlength{\tabcolsep}{3.5pt}
\resizebox{\linewidth}{!}{%
\begin{tabular}{llccccccc}
\toprule
Model & Projection & Shape & Mean / Max $\kappa_4$ & $\mathrm{CV}_{\mathrm{row}}$ / $\mathrm{CV}_{\mathrm{col}}$ & Row/Col RMS ($d{=}2$) & Row/Col RMS ($d{=}4$) & $d{=}2$ (R/C) & $d{=}4$ (R/C) \\
\midrule
Phi-3.5-mini & \texttt{qkv\_proj} & $9216{\times}3072$ & 4.7 / \textbf{64.5} & \textbf{0.258} / 0.060 & 1.19 / 1.00 & \textbf{1.35} / 1.01 & 31 / 1 & 30 / 2 \\
 & \texttt{gate\_up\_proj} & $16384{\times}3072$ & 0.3 / 1.3 & \textbf{0.107} / 0.017 & 1.08 / 1.00 & 1.08 / 1.00 & 28 / 4 & 27 / 5 \\
 & \texttt{o\_proj} & $3072{\times}3072$ & 2.2 / \textbf{24.8} & 0.074 / \textbf{0.107} & 1.00 / 1.03 & 1.01 / \textbf{1.07} & \textbf{27 / 5} & \textbf{8 / 24} \\
 & \texttt{down\_proj} & $3072{\times}8192$ & 1.0 / 6.0 & 0.043 / \textbf{0.057} & 1.00 / 1.00 & 1.00 / 1.00 & 3 / 29 & 2 / 30 \\
\midrule
Qwen2.5-3B & \texttt{q\_proj} & $2048{\times}2048$ & 2.0 / 6.0 & \textbf{0.305} / 0.108 & 1.08 / 1.00 & \textbf{1.17} / 1.01 & 1 / 35 & 26 / 10 \\
 & \texttt{k\_proj} & $256{\times}2048$ & 2.0 / 5.4 & \textbf{0.318} / 0.140 & 1.16 / 1.01 & \textbf{1.18} / 1.01 & 10 / 26 & 33 / 3 \\
 & \texttt{v\_proj} & $256{\times}2048$ & 0.9 / 5.5 & 0.074 / 0.183 & 1.12 / 1.01 & 1.13 / 1.02 & 12 / 24 & 31 / 5 \\
 & \texttt{o\_proj} & $2048{\times}2048$ & 1.8 / 4.5 & 0.157 / 0.151 & 1.01 / 1.07 & 1.01 / 1.16 & 0 / 36 & 35 / 1 \\
 & \texttt{gate\_proj} / \texttt{up\_proj} & $11008{\times}2048$ & 2.4 / 46.1 & 0.289 / 0.066 & 1.00 / 1.00 & 1.01 / 1.01 & 9 / 63 & 67 / 5 \\
 & \texttt{down\_proj} & $2048{\times}11008$ & 2.9 / 39.0 & 0.103 / 0.233 & 1.00 / 1.00 & 1.01 / 1.01 & 0 / 36 & 26 / 10 \\
\bottomrule
\end{tabular}%
}
\end{table}

\section{Limitations, Broader Impact, and Conclusion}
\label{sec:conclusion}
\paragraph{Limitations.} First, while our prototype ARM NEON and Apple Metal decode kernels achieve $6.18\times$--$13.75\times$ speedups over eager PyTorch, end-to-end serving tokens/second depends heavily on hardware matrix engines (Apple AMX, ARMv9 \texttt{i8mm}/\texttt{SME}, GPU Tensor Cores) and backend-specific fusion or pipelining schedules. Second, although our experiments scale up to $7.24\text{B}$ (\texttt{Mistral-7B-v0.1}), $24\text{ GB}$ unified memory constrained per-task zero-shot evaluations to $N{=}200$--$300$ samples on $0.5\text{B}$--$3.8\text{B}$ models and prevented testing $13\text{B}$--$70\text{B}$ models. Third, uniform $2$-bit coding ($2.25\text{ BPW}$) collapses without Hessian feedback or QAT, and unit-gain zero-shot transfer requires per-layer RMS gain calibration on models with $>2\times$ scale shift and extreme kurtosis (\texttt{SmolLM2-1.7B}).

\paragraph{Broader Impact Statement.} Low-bit, calibration-free weight compression lowers the memory footprint and energy consumption of open-weight LLM inference, broadening access on consumer laptops and edge devices without requiring private or domain-specific calibration corpora. As with any efficiency method, lowering deployment barriers may also reduce the cost of misusing pretrained models; moreover, aggressive quantization (e.g., $2$--$3$-bit) can silently degrade factual calibration and reasoning reliability, reinforcing the importance of reporting downstream task retention alongside perplexity.

\paragraph{Conclusion.} We introduced \texttt{3D-AE} (cross-layer projection pairing) and \texttt{3D-Fold} (intra-layer paired row/column self-folding with $1$-bit per-layer routing)---two calibration-free, rotation-free weight autoencoder codecs with a transcendental-free $5.0$-MAC/weight decoder. Across seven LLMs spanning $0.5\text{B}$ to $7.24\text{B}$ parameters at $4.25\text{ BPW}$, our codecs gain $+1.09$--$1.76\text{ dB}$ SNR over \texttt{MXFP4} and $+0.50$--$1.36\text{ dB}$ over \texttt{GroupRTN}/\texttt{Hadamard}, achieve best \texttt{C4} perplexity ($8.844$) and Top-1 ($89.94\%$) on \texttt{Mistral-7B-v0.1}, transfer zero-shot across model families and $14.5\times$ scale jumps, retain $97.62\%$ of \texttt{FP16} zero-shot accuracy across six reasoning tasks ($71.00\%$ on \texttt{Qwen2.5-3B}), and achieve $6.18\times$--$13.75\times$ decode speedups on ARM NEON and Apple Metal. Mechanistic inspection revealed that SGD spontaneously discovers a $\pm 0.5$ $4{\times}4$ Walsh--Hadamard micro-rotation coupled with super-linear quadratic companding, while layer-wise kurtosis and channel-variance anisotropy explain the exact operational regimes of cross-layer pairing vs.\ intra-layer self-folding.

\bibliography{references}
\bibliographystyle{tmlr}

\clearpage
\appendix

\section{Attention-Only Validation and Layer-Wise SNR Profiles}
\label{app:snr}
\begin{figure}[h]
\centering
\begin{minipage}[t]{0.49\linewidth}
\centering
\includegraphics[width=\linewidth]{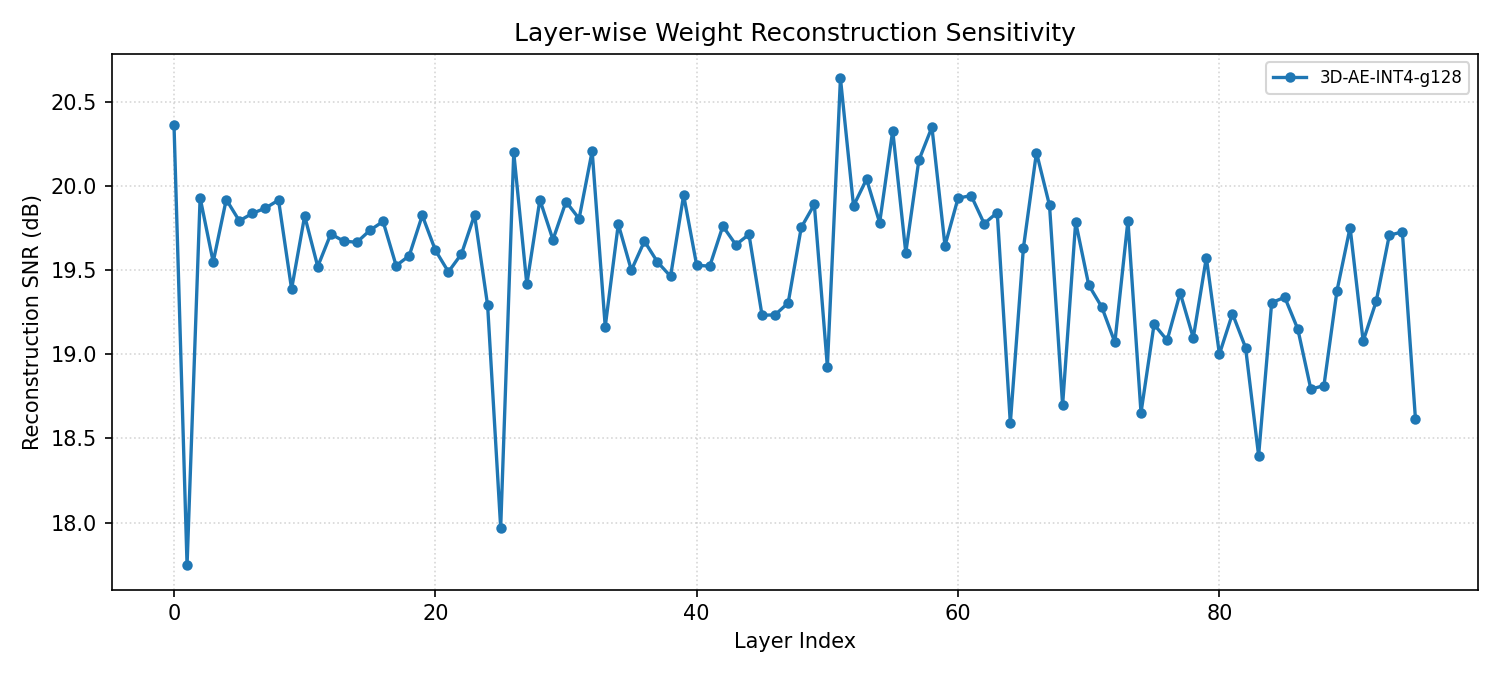}
\caption{Layer-wise SNR across all $96$ Q/K/V/O attention projections of \texttt{Qwen/Qwen2.5-0.5B}.}
\label{fig:attn_snr}
\end{minipage}\hfill
\begin{minipage}[t]{0.49\linewidth}
\centering
\includegraphics[width=\linewidth]{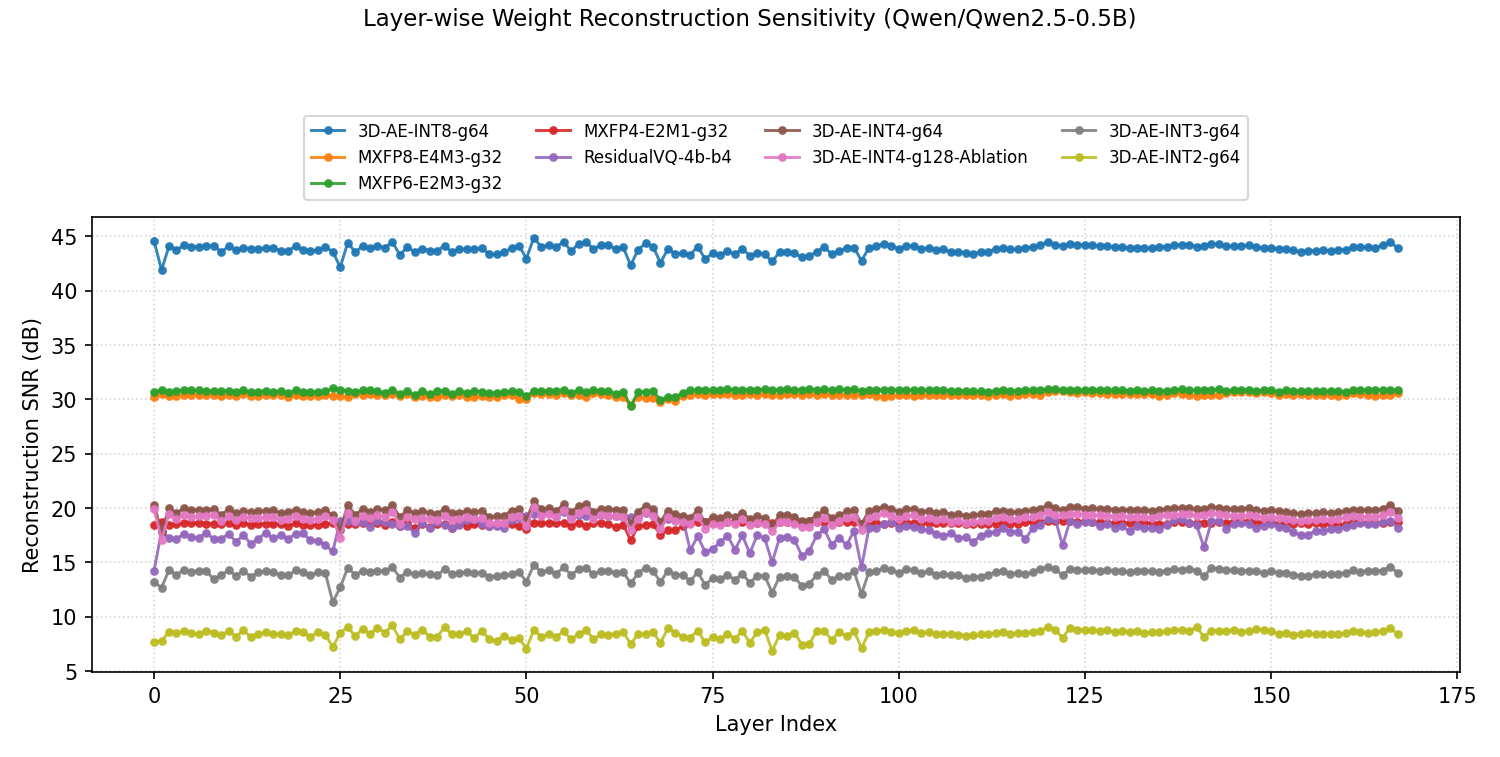}
\caption{Full-model layer-wise SNR across $168$ layers of \texttt{Qwen/Qwen2.5-0.5B} for all ablations and bitwidths.}
\label{fig:ablation_snr}
\end{minipage}
\end{figure}

\begin{figure}[h]
\centering
\begin{minipage}[t]{0.32\linewidth}
\centering
\includegraphics[width=\linewidth]{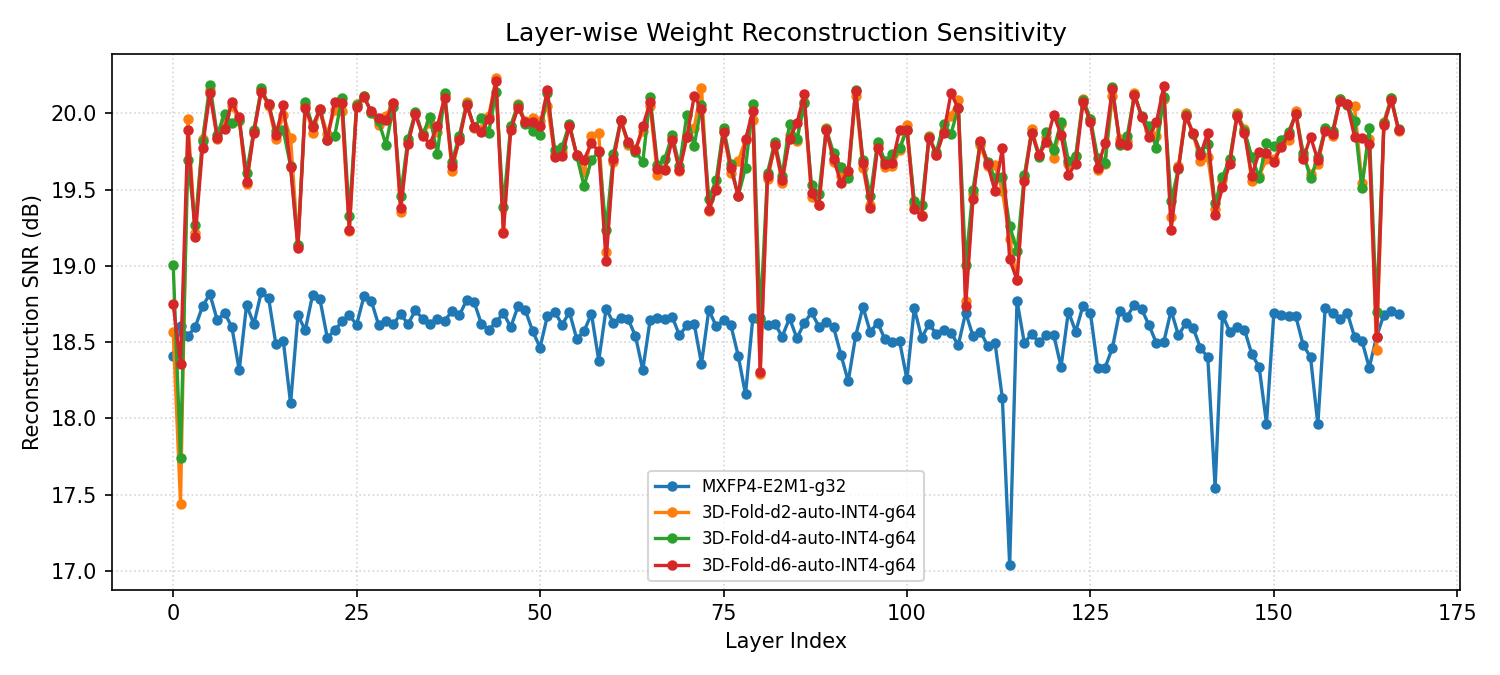}
\end{minipage}\hfill
\begin{minipage}[t]{0.32\linewidth}
\centering
\includegraphics[width=\linewidth]{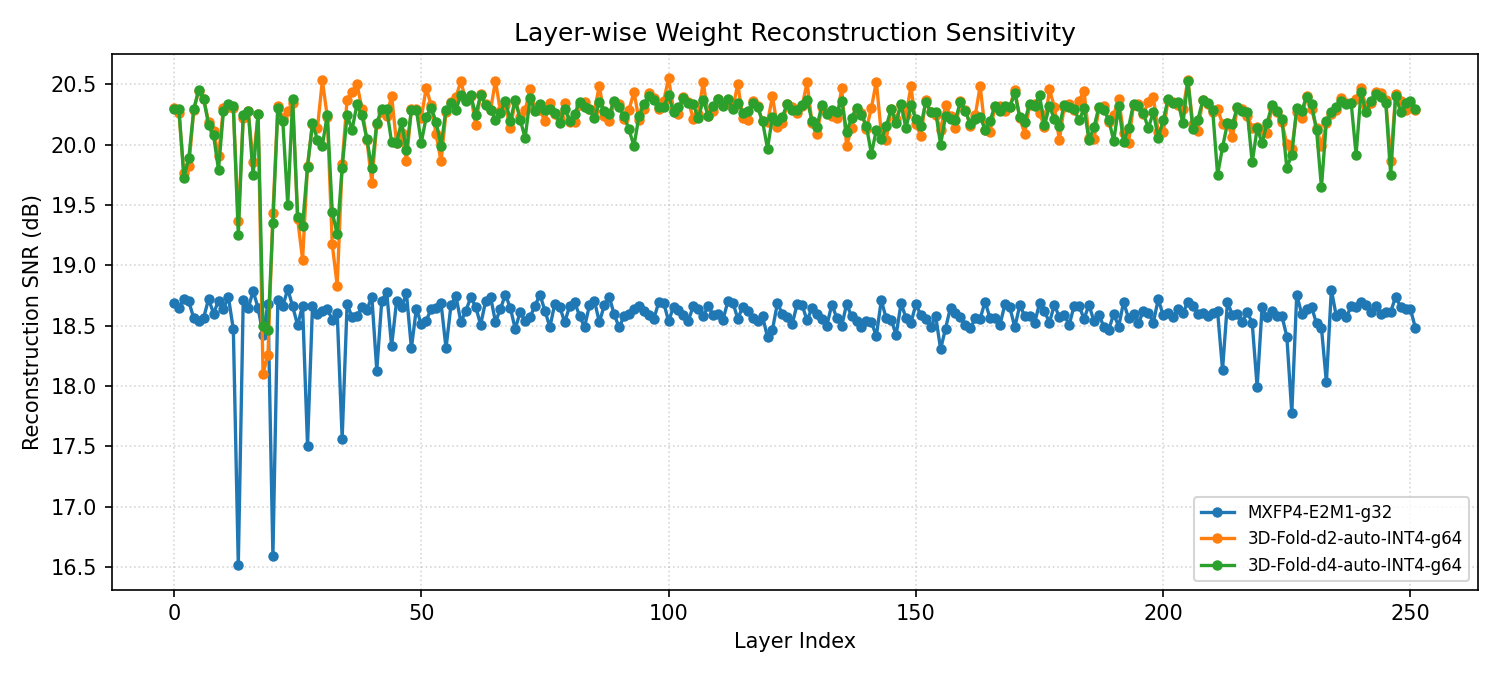}
\end{minipage}\hfill
\begin{minipage}[t]{0.32\linewidth}
\centering
\includegraphics[width=\linewidth]{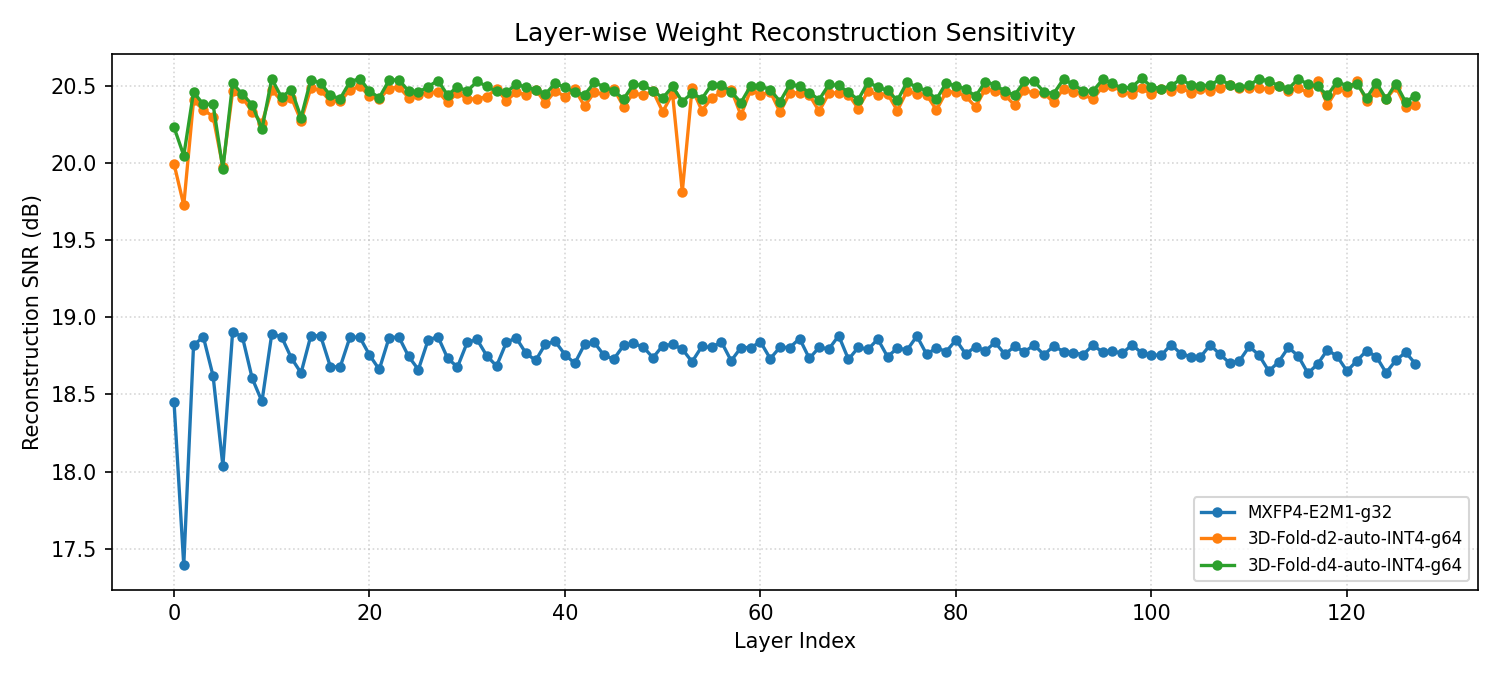}
\end{minipage}
\caption{Layer-wise SNR under intra-layer \texttt{3D-Fold} vs.\ \texttt{MXFP4} on \texttt{Qwen2.5-0.5B} ($d\in\{2,4,6\}$, left), \texttt{Qwen2.5-3B} ($d\in\{2,4\}$, middle), and fused-projection \texttt{Phi-3.5-mini-instruct} ($d\in\{2,4\}$, right).}
\label{fig:fold_snr}
\end{figure}

\begin{figure}[h]
\centering
\begin{minipage}[t]{0.32\linewidth}
\centering
\includegraphics[width=\linewidth]{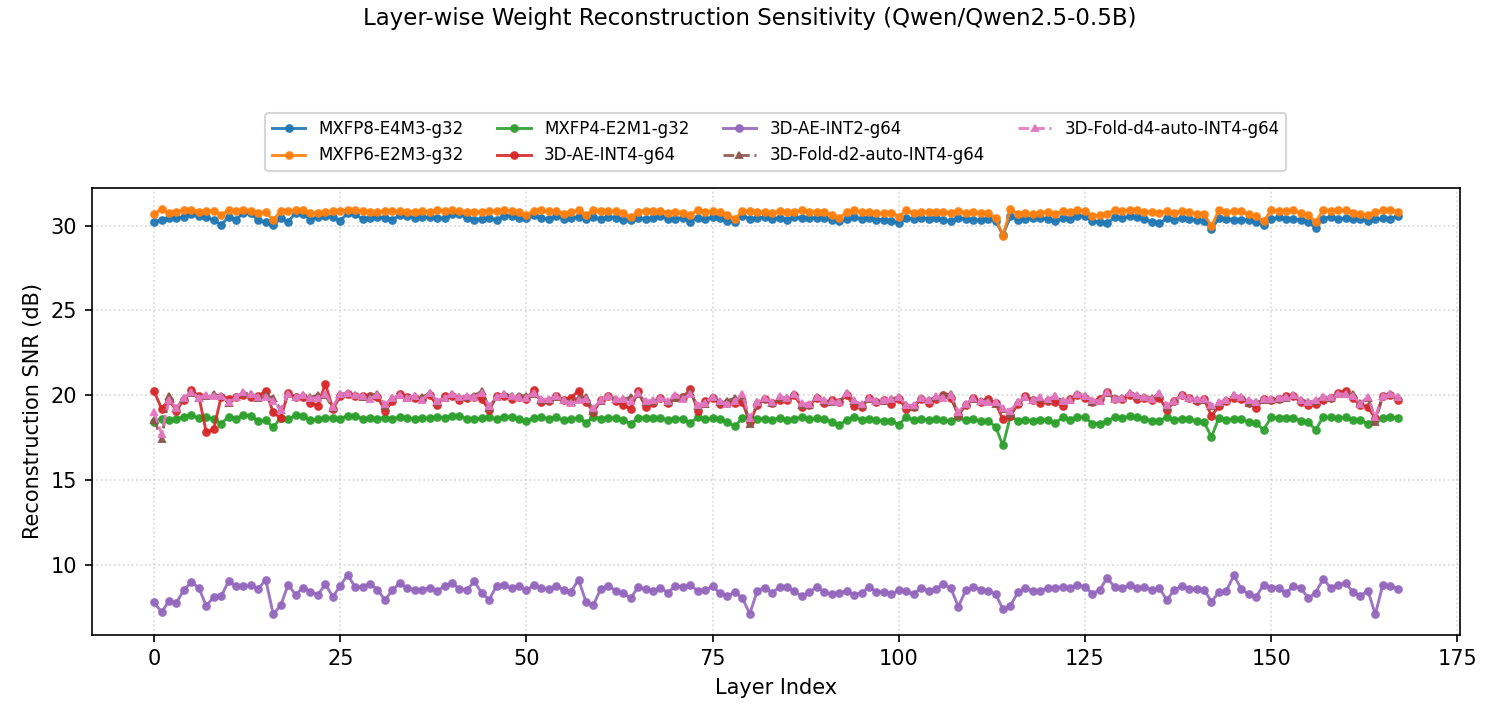}
\end{minipage}\hfill
\begin{minipage}[t]{0.32\linewidth}
\centering
\includegraphics[width=\linewidth]{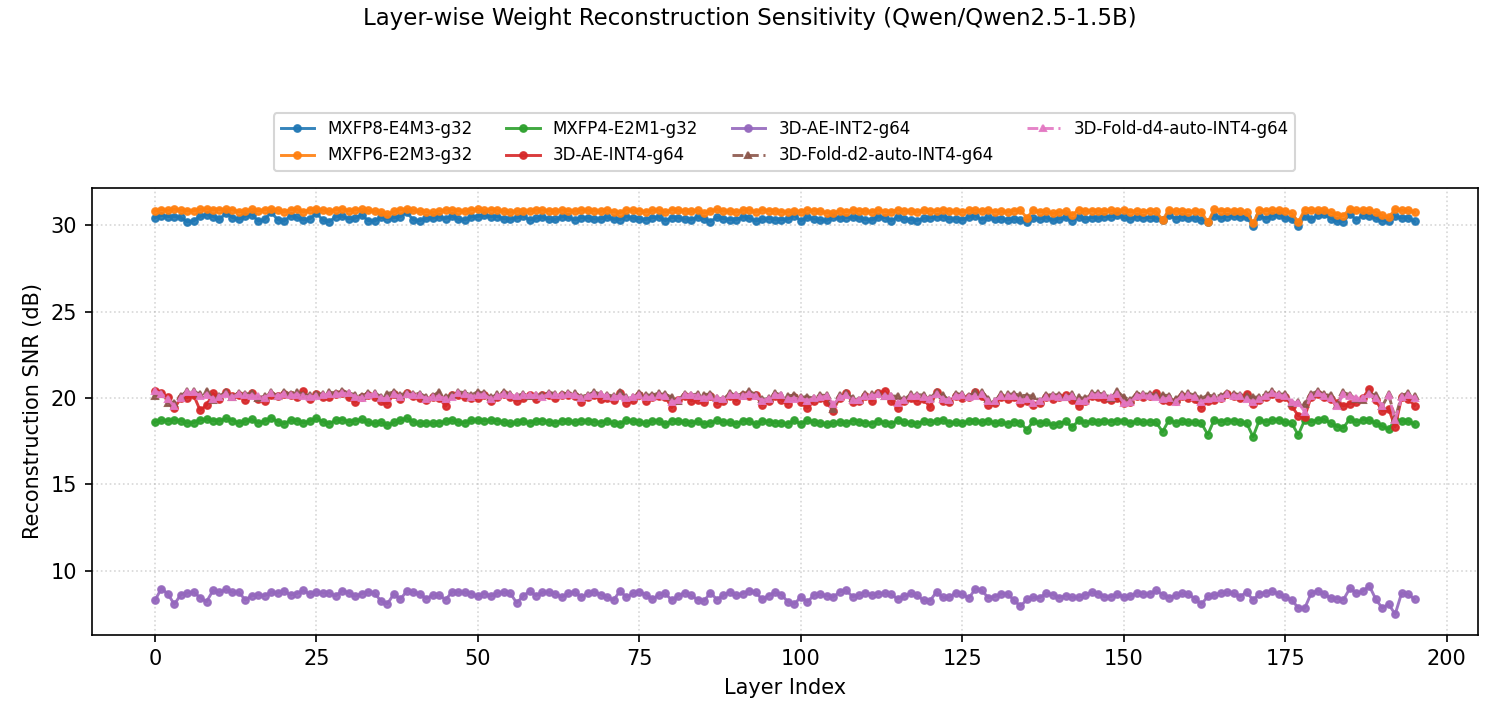}
\end{minipage}\hfill
\begin{minipage}[t]{0.32\linewidth}
\centering
\includegraphics[width=\linewidth]{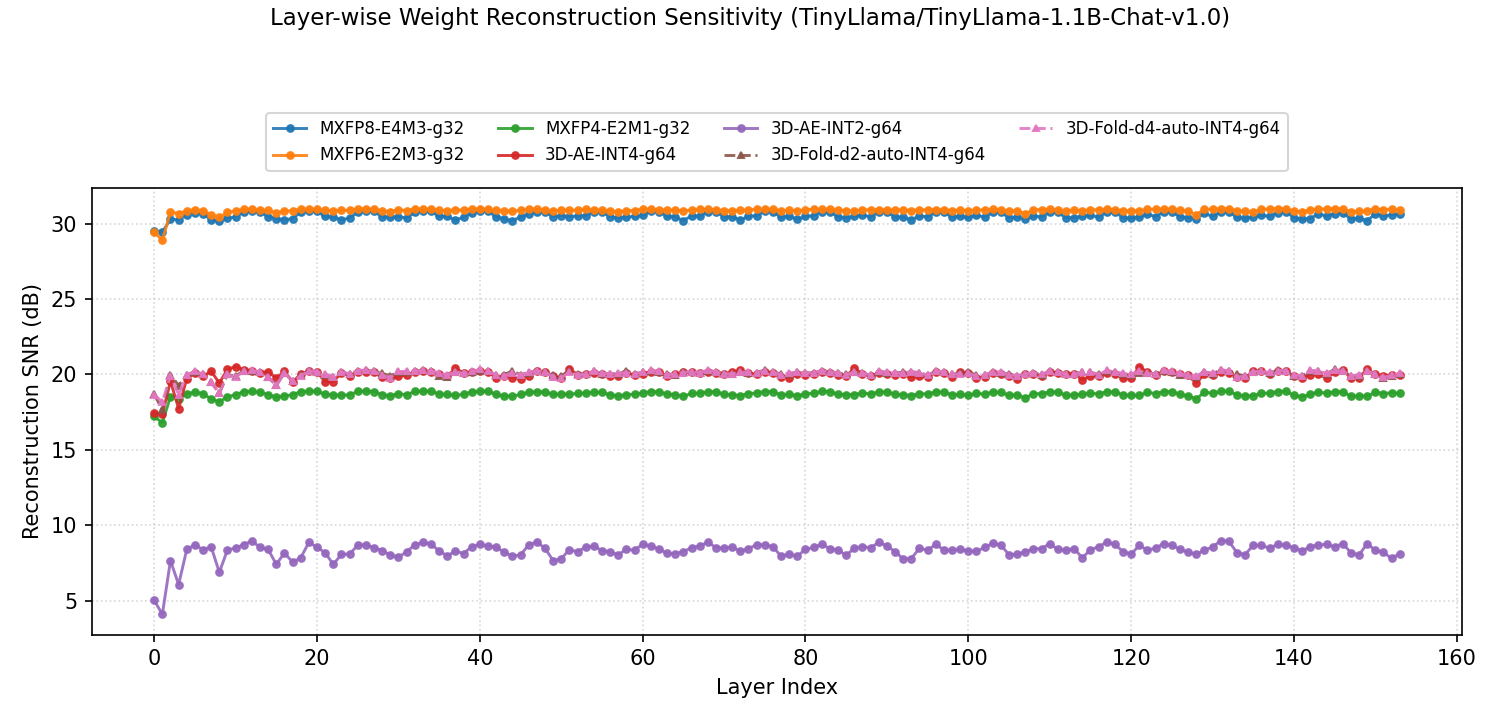}
\end{minipage}\\[0.6em]
\begin{minipage}[t]{0.32\linewidth}
\centering
\includegraphics[width=\linewidth]{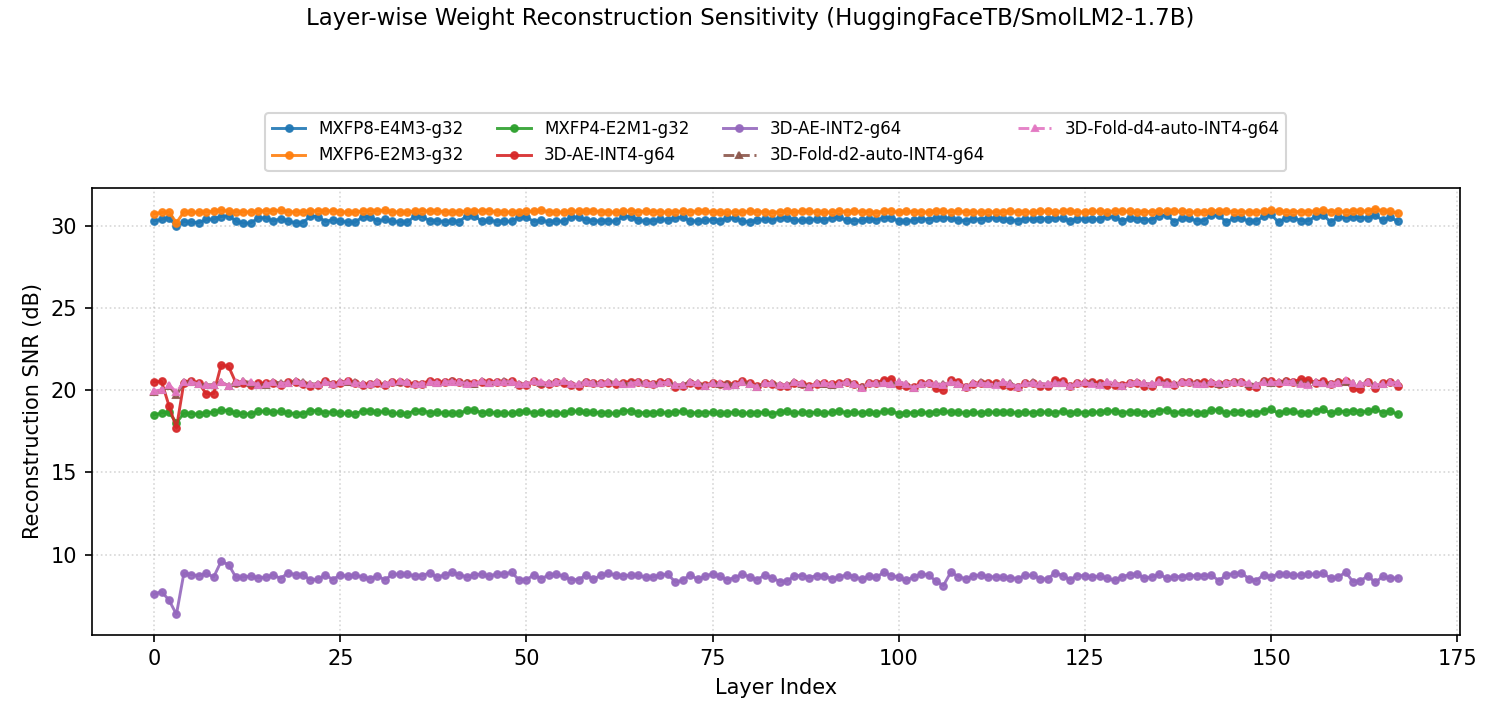}
\end{minipage}\hfill
\begin{minipage}[t]{0.32\linewidth}
\centering
\includegraphics[width=\linewidth]{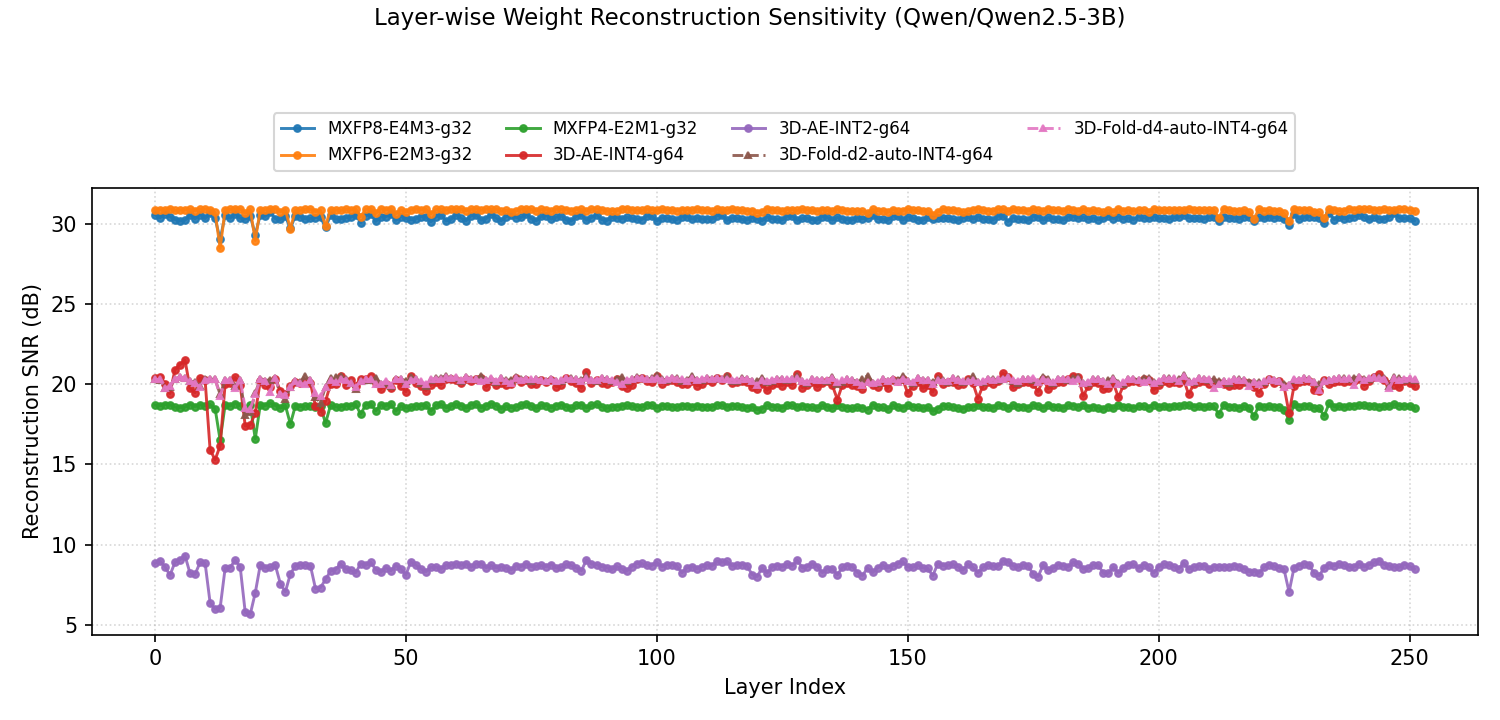}
\end{minipage}\hfill
\begin{minipage}[t]{0.32\linewidth}
\centering
\includegraphics[width=\linewidth]{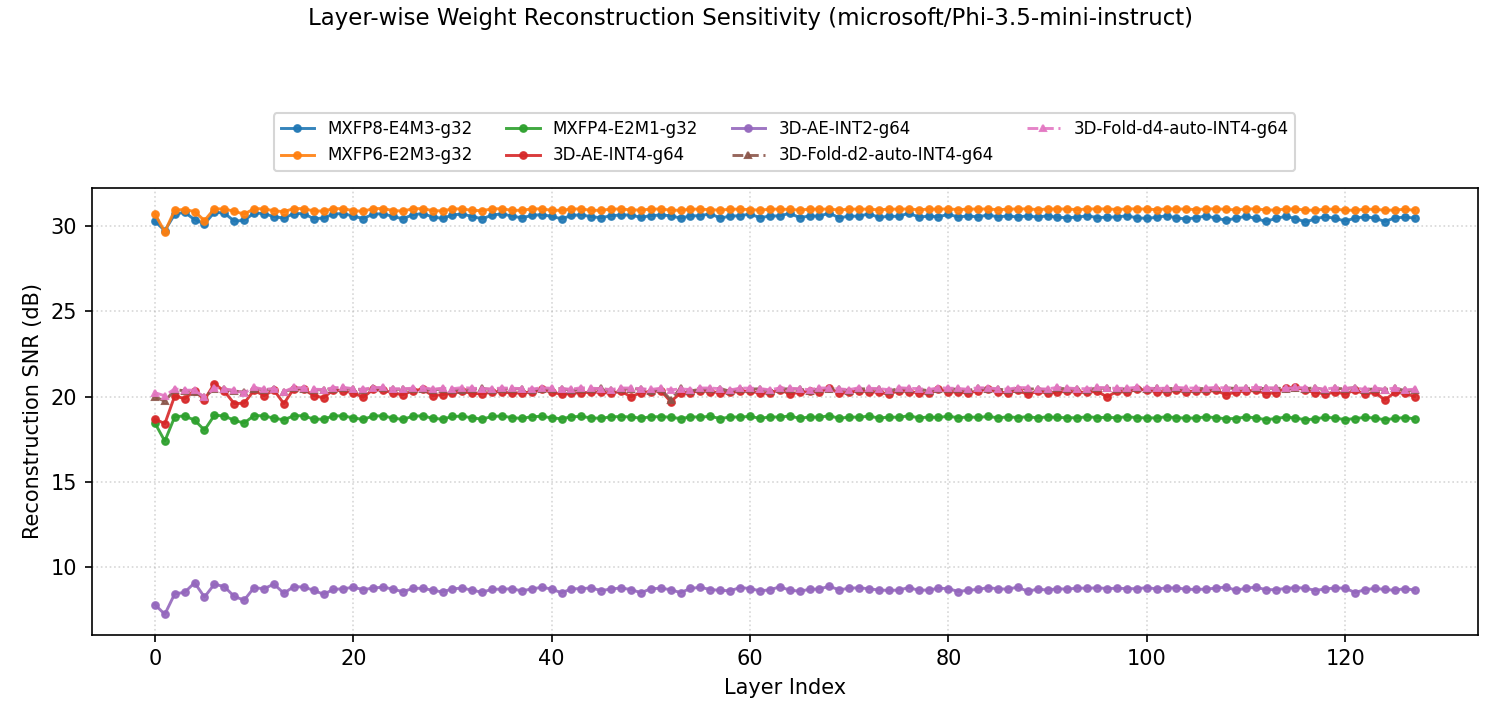}
\end{minipage}
\caption{Layer-wise reconstruction SNR across all quantized linear layers of six LLMs comparing \texttt{MXFP8/6/4}, \texttt{3D-AE-INT4/INT2}, and top-2 \texttt{3D-Fold} ($d\in\{2,4\}$).}
\label{fig:all_snr_curves}
\end{figure}

As an initial validation, training \texttt{3D-AE} from scratch on all $96$ attention projections (\texttt{q/k/v/o\_proj}) of \texttt{Qwen/Qwen2.5-0.5B} ($20$ epochs, $4$-bit, $g{=}128$) raises validation SNR from $-0.23\text{ dB}$ (Epoch $0$) to $19.38\text{ dB}$ (Epoch $20$). Table~\ref{tab:attn_val} and Fig.~\ref{fig:attn_snr} summarize evaluation over $32{,}768$ \texttt{WikiText-2} tokens. Figs.~\ref{fig:ablation_snr}--\ref{fig:all_snr_curves} provide full layer-wise reconstruction SNR profiles across all ablations, fold depths, and six evaluated LLMs.

\begin{table}[h]
\caption{Measured 4-bit \texttt{3D-AE} evaluation on \texttt{Qwen/Qwen2.5-0.5B} ($96$ Q/K/V/O layers; $32{,}768$ WikiText-2 tokens).}
\label{tab:attn_val}
\centering
\scriptsize
\begin{tabular}{lccccc}
\toprule
Method & Effective BPW & Mean SNR (dB) $\uparrow$ & Wiki2 PPL $\downarrow$ & Mean KL $\downarrow$ & Top-1 (\%) $\uparrow$ \\
\midrule
FP16-Reference & 16.00 & $\infty$ & 12.077 & -- & -- \\
\textbf{3D-AE-INT4-g128 (Ours)} & \textbf{4.13} & \textbf{19.51} & \textbf{13.004} & \textbf{0.0767} & \textbf{87.88} \\
\bottomrule
\end{tabular}
\end{table}

\clearpage
\section{Full-Depth Weight Texture Heatmaps (All Seven Models)}
\label{app:heatmaps}
\begin{figure}[h]
\centering
\begin{minipage}[t]{0.32\linewidth}
\centering
\includegraphics[width=\linewidth,height=0.38\textheight,keepaspectratio]{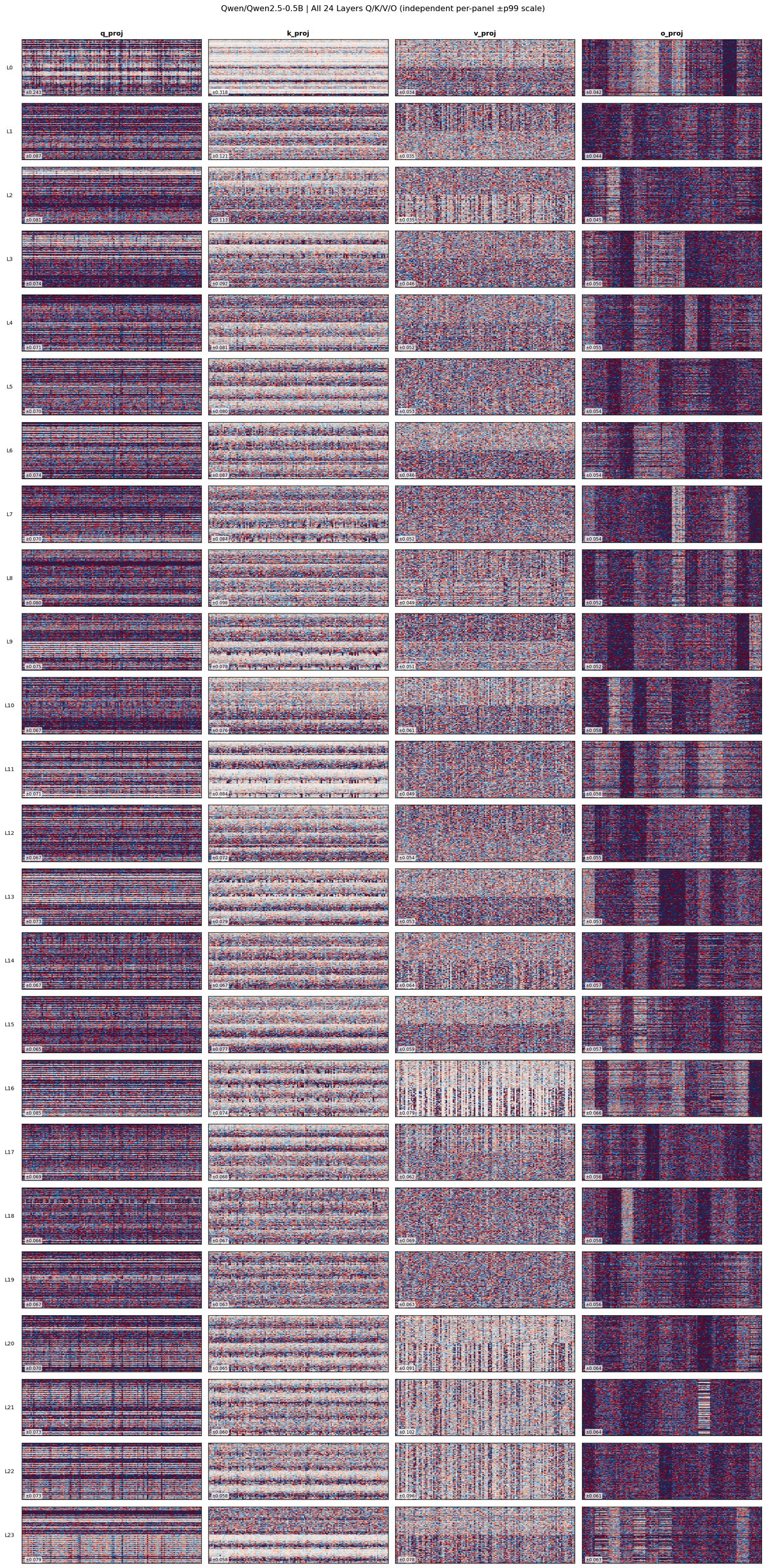}
\par\smallskip\scriptsize\texttt{Qwen2.5-0.5B (24L)}
\end{minipage}\hfill
\begin{minipage}[t]{0.32\linewidth}
\centering
\includegraphics[width=\linewidth,height=0.38\textheight,keepaspectratio]{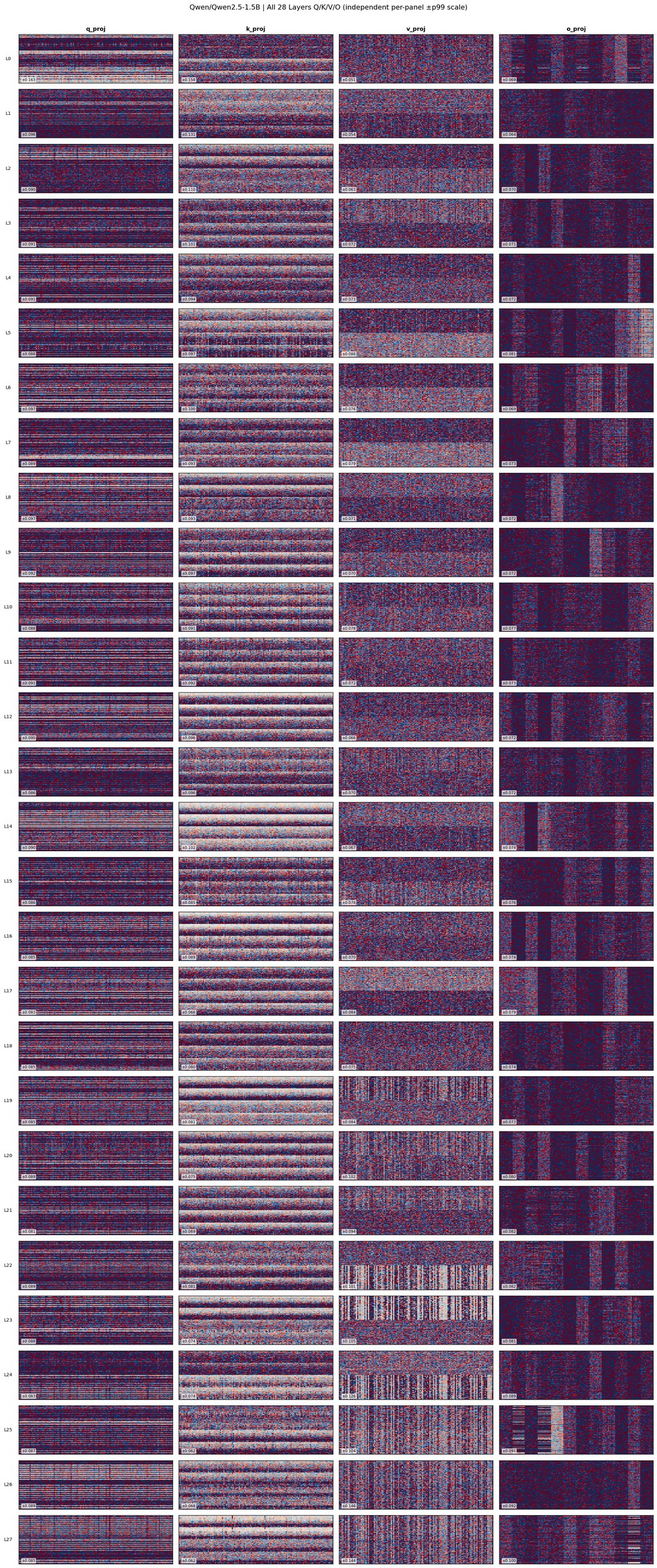}
\par\smallskip\scriptsize\texttt{Qwen2.5-1.5B (28L)}
\end{minipage}\hfill
\begin{minipage}[t]{0.32\linewidth}
\centering
\includegraphics[width=\linewidth,height=0.38\textheight,keepaspectratio]{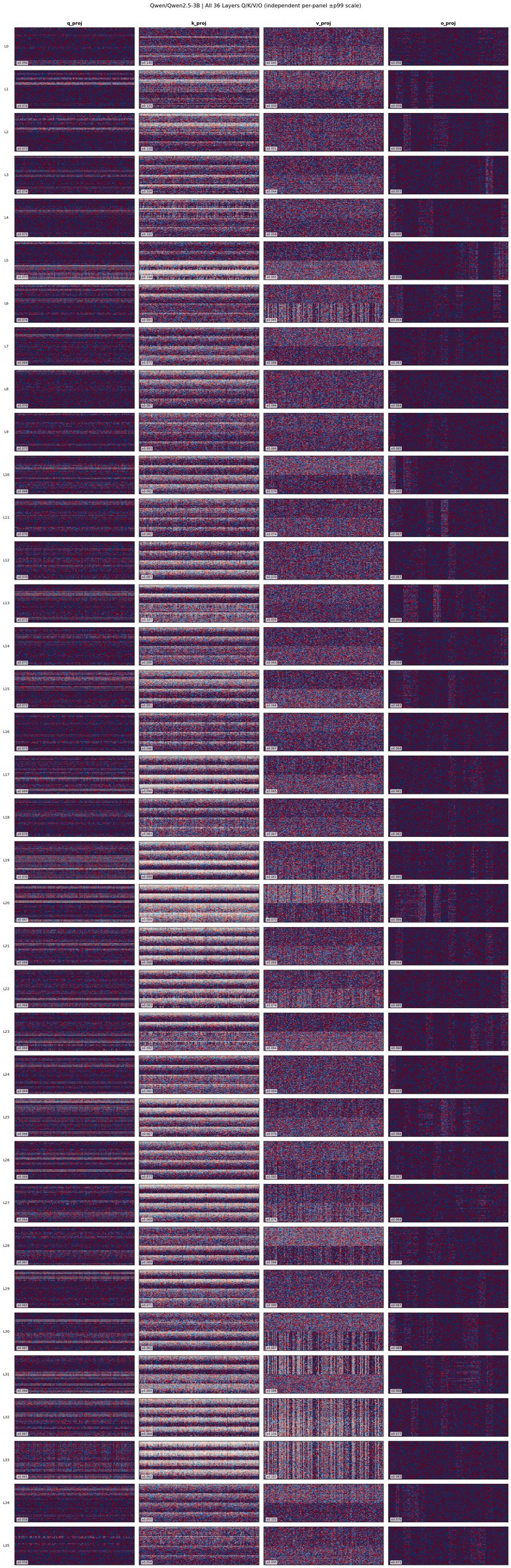}
\par\smallskip\scriptsize\texttt{Qwen2.5-3B (36L)}
\end{minipage}
\caption{Full-depth Q/K/V/O weight texture heatmaps ($\pm p_{99}$ scaling per panel) for \texttt{Qwen2.5-0.5B}, \texttt{Qwen2.5-1.5B}, and \texttt{Qwen2.5-3B}.}
\label{fig:heatmaps_a}
\end{figure}

\begin{figure}[h]
\centering
\begin{minipage}[t]{0.24\linewidth}
\centering
\includegraphics[width=\linewidth,height=0.38\textheight,keepaspectratio]{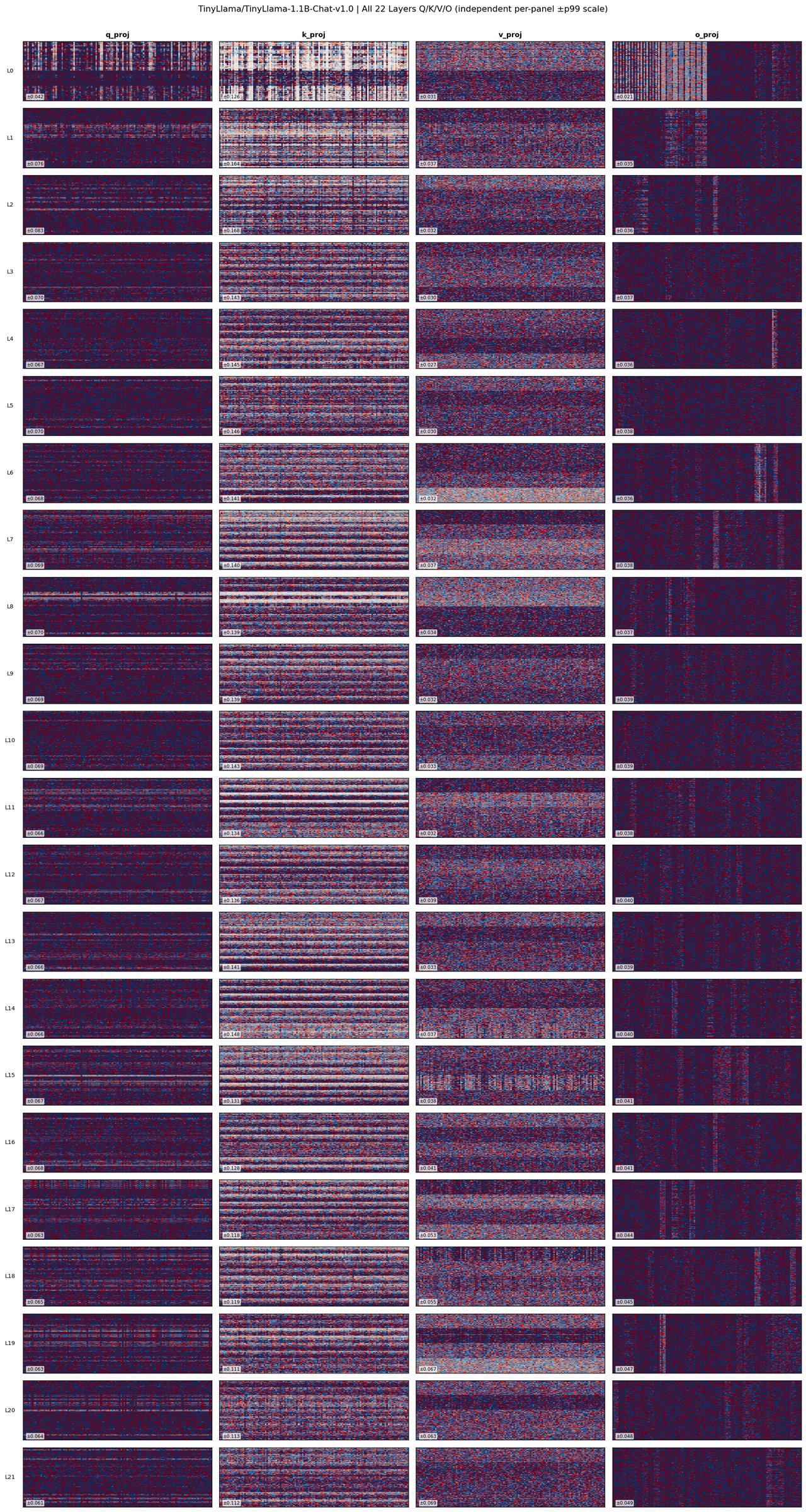}
\par\smallskip\scriptsize\texttt{TinyLlama-1.1B (22L)}
\end{minipage}\hfill
\begin{minipage}[t]{0.24\linewidth}
\centering
\includegraphics[width=\linewidth,height=0.38\textheight,keepaspectratio]{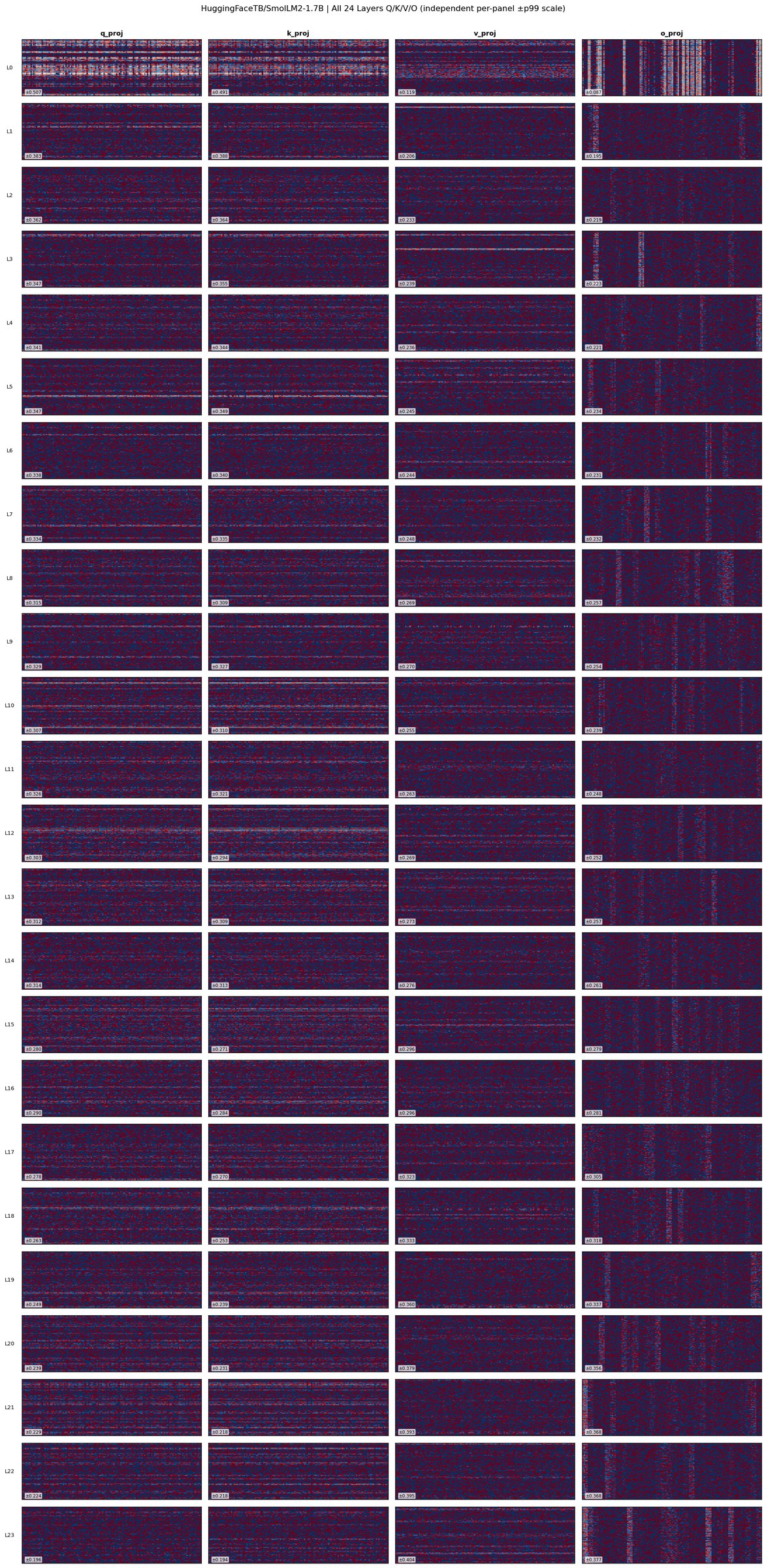}
\par\smallskip\scriptsize\texttt{SmolLM2-1.7B (24L)}
\end{minipage}\hfill
\begin{minipage}[t]{0.24\linewidth}
\centering
\includegraphics[width=\linewidth,height=0.38\textheight,keepaspectratio]{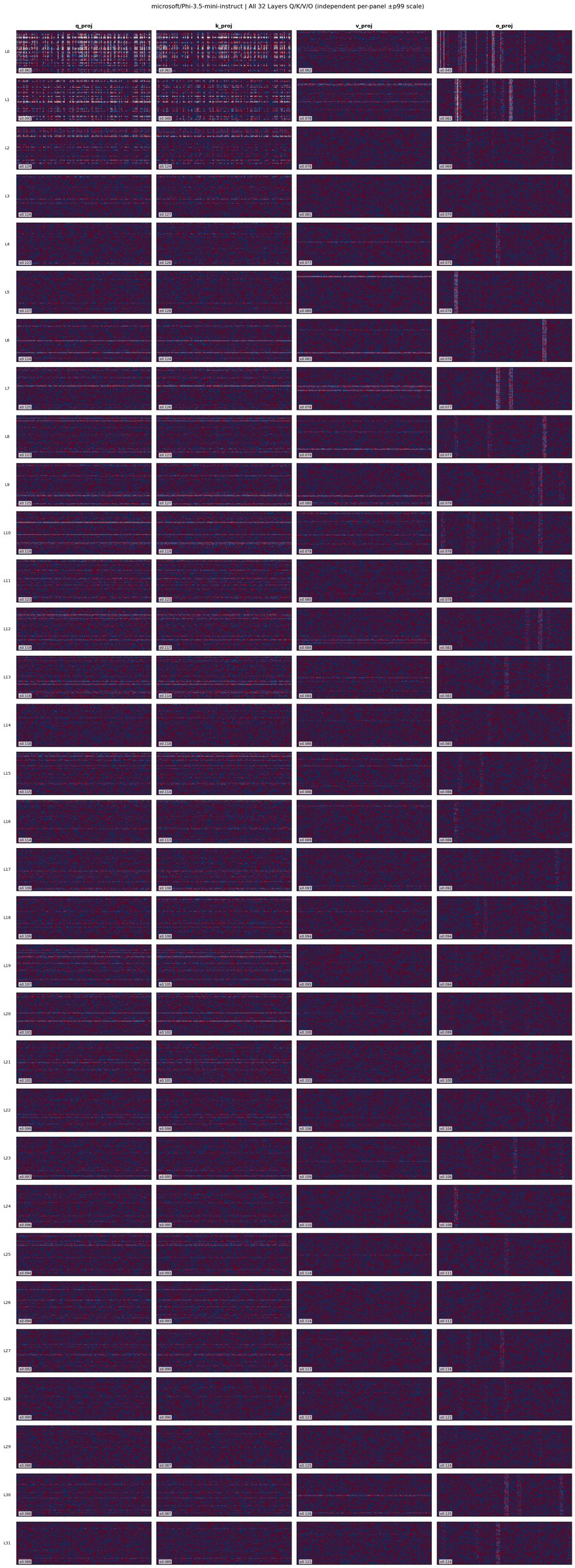}
\par\smallskip\scriptsize\texttt{Phi-3.5-mini (32L)}
\end{minipage}\hfill
\begin{minipage}[t]{0.24\linewidth}
\centering
\includegraphics[width=\linewidth,height=0.38\textheight,keepaspectratio]{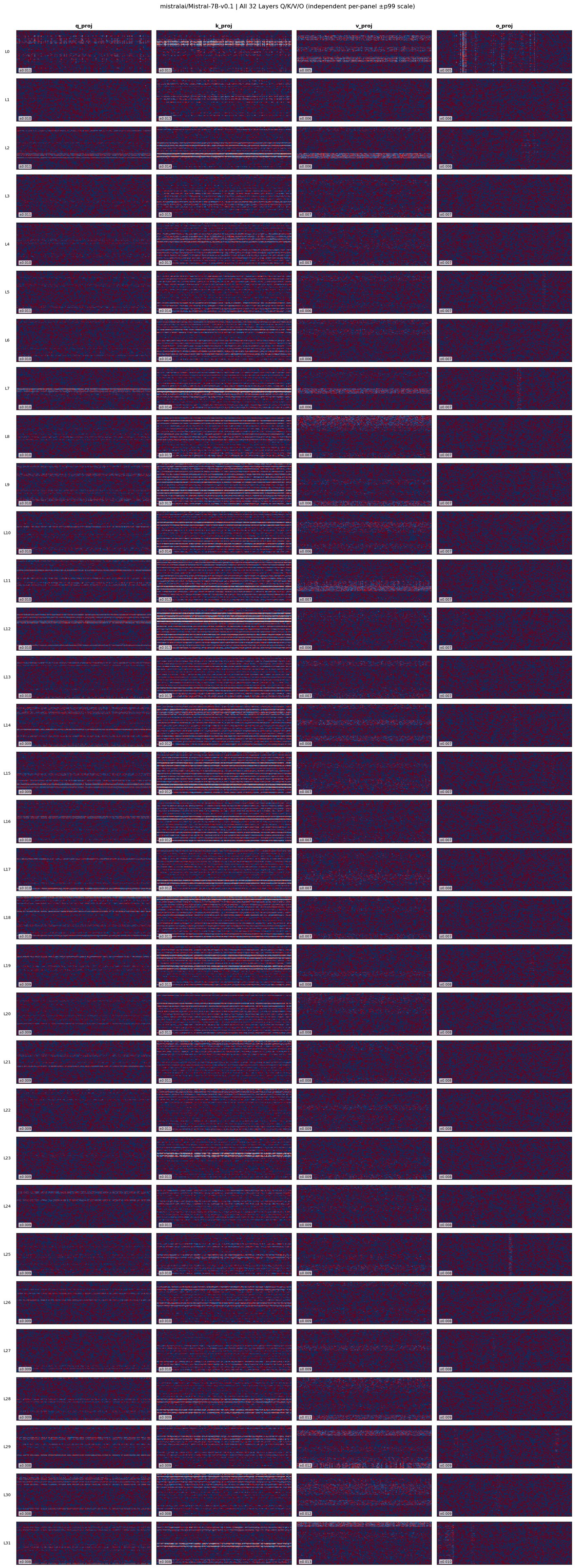}
\par\smallskip\scriptsize\texttt{Mistral-7B-v0.1 (32L)}
\end{minipage}
\caption{Full-depth Q/K/V/O weight texture heatmaps ($\pm p_{99}$ scaling per panel) for non-\texttt{Qwen} architectures: \texttt{TinyLlama-1.1B}, \texttt{SmolLM2-1.7B}, \texttt{Phi-3.5-mini-instruct}, and \texttt{Mistral-7B-v0.1}.}
\label{fig:heatmaps_b}
\end{figure}

Figs.~\ref{fig:heatmaps_a}--\ref{fig:heatmaps_b} visualize all-layer \texttt{q\_proj}, \texttt{k\_proj}, \texttt{v\_proj}, and \texttt{o\_proj} matrices ($\pm p_{99}$ independent per-panel scaling) across all seven evaluated LLMs, spanning both the \texttt{Qwen2.5} family and four distinct architectures (\texttt{TinyLlama-1.1B}, \texttt{SmolLM2-1.7B}, \texttt{Phi-3.5-mini-instruct}, and \texttt{Mistral-7B-v0.1}). Standard separate-projection models (\texttt{Qwen2.5-0.5B/1.5B}, \texttt{TinyLlama-1.1B}, \texttt{SmolLM2-1.7B}, and \texttt{Mistral-7B-v0.1}) exhibit persistent row-banded and column-striped patterns across consecutive layers, motivating \texttt{3D-AE} (and explaining \texttt{Mistral-7B}'s high cross-layer column correlation of $0.586$). Outlier-heavy \texttt{o\_proj}/\texttt{down\_proj} blocks and fused \texttt{qkv\_proj} matrices in \texttt{Phi-3.5-mini-instruct} introduce sharp intra-slice magnitude transitions that explain why intra-layer \texttt{3D-Fold} stabilizes \texttt{Qwen2.5-3B} and \texttt{Phi-3.5-mini-instruct}.

\section{Compute Environment, Training Budget, and Public Assets}
\label{app:repro}
\paragraph{Hardware and Runtime.} All autoencoder training, compression, perplexity, kernel microbenchmarks, zero-shot evaluations, and $7\text{B}$ experiments were executed on a single Apple Silicon M4 system ($24\text{ GB}$ unified memory, PyTorch with Apple \texttt{MPS} and \texttt{arm64} NEON C++ extensions). Training one shared \texttt{3D-AE} codec takes $\approx 4.5\text{ min}$ on \texttt{Qwen2.5-0.5B} ($264$--$285\text{ s}$, $20$ epochs), scaling to ${\sim}25\text{ min}$ on $3\text{B}$--$3.8\text{B}$ models and ${\sim}65$--$75\text{ min}$ on \texttt{Mistral-7B-v0.1} ($12$ epochs, $16$ batches/unit). Zero-shot transfer compression runs in $38\text{ s}$ ($1.1\text{B}$) to $11.5\text{ min}$ ($7.24\text{B}$) with zero training.

\paragraph{Code Availability.} Complete source code for \texttt{3D-AE}, \texttt{3D-Fold}, quantization baselines, native ARM NEON/Apple Metal/CUDA decode kernels, and end-to-end benchmark reproduction scripts is released under the MIT license at \url{https://github.com/harshvardhankumarh/llm-3d-compress}.

\paragraph{Models and Datasets Used.} All evaluated assets are publicly available open-weight models and benchmarks: \texttt{Qwen/Qwen2.5-0.5B/1.5B/3B} (Apache-2.0), \texttt{TinyLlama/TinyLlama-1.1B-Chat-v1.0} (Apache-2.0), \texttt{HuggingFaceTB/SmolLM2-1.7B} (Apache-2.0), \texttt{microsoft/Phi-3.5-mini-instruct} (MIT), \texttt{mistralai/Mistral-7B-v0.1} (Apache-2.0), \texttt{WikiText-2} (CC-BY-SA-3.0), \texttt{C4} (ODC-BY), \texttt{AI2-ARC} (CC-BY-SA-4.0), \texttt{PIQA} (AFL-3.0), \texttt{WinoGrande} (Apache-2.0), \texttt{BoolQ} (CC-BY-SA-3.0), and \texttt{HellaSwag} (MIT).

\end{document}